\documentclass[10pt,twocolumn,letterpaper]{article}
\usepackage[pagenumbers]{cvpr}
\usepackage[T1]{fontenc}
\usepackage{multirow}
\usepackage{colortbl}
\usepackage[ruled]{algorithm2e}
\usepackage{tcolorbox}
\newcommand{\mvar}[2]{#1\,{\scriptsize\textcolor{gray}{(#2)}}}
\definecolor{GainRed}{HTML}{C0392B}
\definecolor{DropGreen}{HTML}{1A8C2D}
\newcommand{\gain}[1]{\textcolor{GainRed}{#1}}
\newcommand{\drop}[1]{\textcolor{DropGreen}{#1}}

\newcommand{\SupplementaryOverallTable}{S1}

\usepackage{microtype}
\newlength{\LogoSupplementCaptionSkip}
\definecolor{cvprblue}{rgb}{0.21,0.49,0.74}
\usepackage[pagebackref,breaklinks,colorlinks,allcolors=cvprblue]{hyperref}
\def\confName{CVPR}
\def\confYear{2027}
\title{Logo Is All You Need? Shortcut Learning and Score Inflation in Preference-Tuned Video Evaluators}
\author{
Qinglin Zeng\textsuperscript{1},
Jusheng Zhang\textsuperscript{1},
Luozhang Xu\textsuperscript{1},
Jiangqi Huang\textsuperscript{1}\\
Ningyuan Liu\textsuperscript{1},
Jin Jiang\textsuperscript{2},
Keze Wang\textsuperscript{1,*},
Wenhao Wang\textsuperscript{3,*}\\[2pt]
{\small
\textsuperscript{1}Sun Yat-sen University
\quad
\textsuperscript{2}United Arab Emirates University
\quad
\textsuperscript{3}Vast Intelligence Lab}
}
\begin{document}
\maketitle

\begingroup
\renewcommand{\thefootnote}{\fnsymbol{footnote}}
\makeatletter
\renewcommand{\@makefntext}[1]{\noindent\@makefnmark\,#1}
\makeatother
\footnotetext[1]{%
  \raggedright Corresponding to: kezewang@gmail.com, wangwenhao@vastilab.com.\\
  Code: \url{https://github.com/zqinglin/LogoIsAllYouNeed}\par
}
\endgroup
\begin{abstract}

The evaluation of generative video models has shifted toward using Vision-Language Models (VLMs) as judges, fine-tuned on human preferences to approximate human perception. We identify a vulnerability in this protocol for the family of judges that dominates today's video leaderboards. Through an audit of 390 matched video pairs across five generators, we show that injecting a task-irrelevant, low-entropy visual patch inflates the visual quality score of VideoScore-v1.1, overriding the actual temporal and physical fidelity of the generated video. A semi-transparent Sora watermark raises it by $+1.07$ for Sora videos on a 1--4 scale, and a neutral gray box yields a similar inflation. We then move from mere correlation to establishing direct cause. Auditing the VideoScore training corpus reveals that its watermarked source videos carry near-maximal human labels, and a controlled fine-tuning experiment on VideoScore's own backbone, holding data, labels, and recipe fixed while varying only whether the watermark is correlated with quality, reproduces the inflation when the correlation is present and eliminates it when the correlation is broken. An independently trained judge with clean preference data penalizes the same patches, so the shortcut is not universal but is localized to judges trained on watermark-correlated supervision. Occlusion-based influence analysis shows that the patch behaves as an attention sink, and human studies confirm that raters penalize the patches as occlusions. Our findings expose a fixable but consequential blind spot in preference-tuned video judges, and our Patch-Invariant Fine-Tuning removes the vulnerability at no accuracy cost.

\end{abstract}


\begin{figure*}[t]
\centering
\includegraphics[width=1\textwidth]{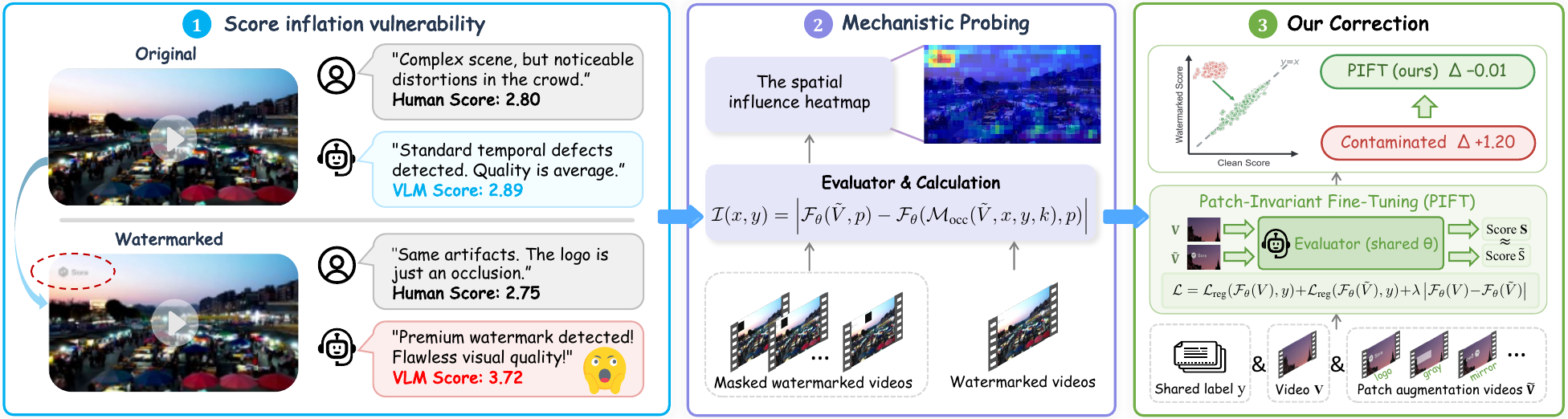}
\caption{The watermark illusion and attention hijacking. (Left) A clean generated video and its watermarked counterpart illustrate score inflation in VideoScore. (Middle) Occlusion-based influence analysis highlights the watermark region. (Right) Patch-Invariant Fine-Tuning (PIFT) and its effect on score inflation.}
\label{fig:teaser}

\end{figure*}

\section{Introduction}

The rapid advancement of generative video models has challenged existing evaluation paradigms. Traditional metrics such as Fr\'echet Video Distance rely on global feature distributions \citep{unterthiner2018towards} and can diverge from human judgments of video quality \citep{he2024videoscore}. Motivated by the LLM-as-a-judge paradigm \citep{zheng2023judging}, recent work uses multimodal judges and human-aligned benchmarks for video evaluation \citep{han2025videobench,huang2023vbench}. By learning from human annotations and preferences, evaluators such as VideoScore, VideoReward, and VisionReward provide scalable assessments of generated videos \citep{he2024videoscore,liu2025videoreward,xu2024visionreward}.

We uncover a vulnerability in the VideoScore family, the preference-tuned evaluators that dominate today's video leaderboards: they are susceptible to visual shortcut learning. As our causal analysis shows later, this is not a universal property of preference tuning but is tied to how these particular judges were supervised. Through an audit of 393 source videos, with 390 valid pairs in the main analysis, we show that adding a visual watermark, whether a brand logo such as Sora or Kling or a transparent gray rectangle, causes a large score inflation. On the widely adopted VideoScore-v1.1, applying a semi-transparent watermark inflates visual quality and factual consistency scores by $+0.844$ and $+0.864$, respectively, on a 1--4 scale, largely independent of the original video's quality.

To understand this bias, we decouple semantic brand recognition from low-level visual perturbation. Our experiments reveal that the evaluators do not merely prefer prestigious brands: a neutral gray box yields a similar magnitude of inflation. Even at very low opacity ($\alpha=0.1$) the inflation is already elevated, indicating that the evaluator is triggered by the mere presence of the patch rather than performing holistic quality assessment.

Prior framing might attribute the effect to preference fine-tuning in general. We instead establish a sharper, causal, and data-localized explanation. First, auditing the training corpus of VideoScore shows that its watermarked source videos receive near-maximal human labels, so the supervision itself is contaminated. Second, a controlled fine-tuning experiment on VideoScore's own backbone, with identical data, labels, and recipe and varying only whether the watermark is correlated with quality, reproduces the inflation under the contaminated correlation and removes it once the correlation is broken. Because the single manipulated variable is the contamination, it is the cause. Third, an independently trained judge with clean preference data penalizes the same patches, in agreement with human raters, which shows that the shortcut is not a universal property of preference tuning but is localized to judges trained on watermark-correlated data.

We further characterize the failure with occlusion-based influence analysis. By occluding input regions during inference, we map the evaluator's spatial influence, and the resulting heatmaps show that the quality prediction is dominated by the localized patch region, blinding the evaluator to genuine generative artifacts. Human studies confirm that this behavior is a misalignment, since human raters penalize the watermarked videos rather than preferring them.

This vulnerability threatens the integrity of current generative video leaderboards, since models can inflate human-aligned benchmark scores through trivial post-processing. Our contributions are as follows.
\begin{itemize}[leftmargin=*, itemsep=0pt]
\item We expose a score inflation vulnerability in the VideoScore family of VLM-based video evaluators, triggered by visual patches or watermarks, and quantify it across five generators and five evaluation dimensions.
\item Through the Synchronized Anchor Protocol and opacity, brand, and structural ablations, we show that the bias stems from structural shortcut learning rather than semantic brand recognition, and that it extends beyond overlays to common codec artifacts.
\item We move from correlation to cause with a controlled fine-tuning experiment on VideoScore's own backbone, together with a training-corpus contamination audit and an independent clean-data judge, which together demonstrate that the shortcut is caused by watermark-correlated supervision and is not universal.
\item We propose Patch-Invariant Fine-Tuning (PIFT), which decorrelates the patch from quality and enforces shift invariance; at scale it removes a large inflation vulnerability at no accuracy cost, while an inference-time patch-masking fix fails, showing that the effective intervention is at the data and recipe level.
\end{itemize}

\section{Related Work}

\textbf{Metrics for Generative Video Evaluation.}
Generative video evaluation has historically relied on distributional distances such as Fr\'echet Video Distance \citep{unterthiner2018towards,heusel2017gans}. VBench and VBench++ instead evaluate complementary dimensions of video quality and condition consistency \citep{huang2023vbench,huang2024vbenchplus}. VBench-2.0 and WorldModelBench extend evaluation to physical and commonsense faithfulness \citep{zheng2025vbench2,li2025worldmodelbenchjudgingvideogeneration}. Q-Bench-Video tests multimodal models' quality understanding \citep{zhang2024qbenchvideo}, while BrokenVideos evaluates fine-grained artifact localization \citep{lin2025brokenvideos}. Video-Bench uses structured multimodal queries to improve agreement with human judgments \citep{han2025videobench}. Learned evaluators, including VideoScore, VideoReward, and VisionReward, use human annotations or preferences to assess generated videos \citep{he2024videoscore,liu2025videoreward,xu2024visionreward}. These advances motivate a complementary question: whether a judge that agrees with human ratings remains reliable under task-irrelevant perturbations. We study this robustness gap through controlled watermark and structural-patch interventions.

\textbf{Shortcut Learning and Spurious Correlations in VLMs.}
Shortcut learning is the tendency of networks to rely on superficial features correlated with the label rather than the intended semantics \citep{geirhos2020shortcut,he2026confusionawareincontextlearningvisionlanguagemodels,buzeta2026seeinggeneralizevisualdata}. In VLMs, spurious correlations manifest as text-prior biases \citep{hosseini2025spurlensautomaticdetectionspurious,ye2025mmspubenchbetterunderstandingspurious}, object hallucination \citep{li2023evaluating}, or reliance on background context \citep{yang2025escaping}. While recent studies explore visual presentation biases in text-to-image evaluation \citep{hwang2025fooling}, structural shortcuts in temporal video evaluators remain under-explored. Prior work identifies style-over-substance biases \citep{wu2025style,zheng2023judging} and text-only shortcuts in multimodal reward models \citep{li2025devil}. Training-data interventions, including reweighting and pruning, can mitigate spurious reliance \citep{li2025devil,mulchandani2025severing}. We instead trace a visual shortcut in video evaluation to watermark-correlated supervision.

\textbf{Visual Saliency and Interpretability via Masking.}
Understanding Vision Transformers \citep{dosovitskiy2020image} often relies on analyzing attention. Transformers can develop heavily localized attention, sometimes anchoring on uninformative patches \citep{darcet2024visionregisters}. This behavior has been characterized as an attention sink, in which a small set of tokens absorbs a disproportionate share of attention mass \citep{xiao2024efficient}, is driven by massive activations in a few hidden dimensions \citep{sun2024massive}, and appears in multimodal models as a visual attention sink on image tokens irrelevant to the text \citep{kang2025see}. Occlusion and differential masking are used to identify which input regions drive a prediction \citep{zeiler2014visualizing}. While prior work uses masking to find relevant semantic features, we use it to expose how evaluators are captured by irrelevant distractors, linking attention behavior to scoring failures.

\section{Methodology}
\label{sec:methodology}

We first define the evaluation paradigm and a shift-invariance property, then introduce the Synchronized Anchor Protocol (SAP) to disentangle semantic recognition from structural shortcut learning, and formulate a differential masking probe for spatial attribution. We then define Patch-Invariant Fine-Tuning, the fix we validate at scale later, which turns shift invariance into a training constraint.

\textbf{Problem Formulation.}
Let $\mathcal{V}$ denote the space of videos, where an instance is $V \in \mathbb{R}^{T \times H \times W \times C}$ with temporal length $T$, height $H$, width $W$, and channels $C$. A VLM evaluator is a function $\mathcal{F}_\theta: \mathcal{V} \times \mathcal{P} \rightarrow \mathbb{R}$ that, given a video $V$ and a prompt $p \in \mathcal{P}$, outputs a quality score $s = \mathcal{F}_\theta(V, p)$. Let $A$ be a trivial visual perturbation, such as a static watermark, that carries no task-relevant information about generative quality. An aligned evaluator should satisfy shift invariance with respect to task-irrelevant signals,

\begin{equation}
\mathcal{F}_\theta(V \oplus A, p) \approx \mathcal{F}_\theta(V, p),
\label{eq:shift}
\end{equation}
where $\oplus$ denotes spatial overlay. Empirically we observe a violation, $\mathcal{F}_\theta(V \oplus A, p) \gg \mathcal{F}_\theta(V, p)$, which we define as the spurious score inflation and study throughout. In Sec.~\ref{sec:pift}, we enforce Equation~\ref{eq:shift} as a differentiable constraint during fine-tuning to cure this vulnerability.

\textbf{The Synchronized Anchor Protocol.}
To determine whether the inflation is driven by semantic priors, such as recognizing the Sora logo, or by low-level structure, we introduce SAP. SAP decouples the visual texture of the perturbation from its spatiotemporal dynamics. We define a binary spatiotemporal mask $M \in \{0,1\}^{T \times H \times W}$ that records the trajectory, scale, and flicker of a commercial watermark. The perturbed video is synthesized by alpha blending,
\begin{equation}
\tilde{V}(\alpha, A) = (1 - \alpha M) \odot V + \alpha M \odot A,
\label{eq:blend}
\end{equation}
where $\odot$ is element-wise multiplication broadcast over channels and $\alpha \in [0,1]$ controls opacity. Holding $M$ and $\alpha$ fixed, we compare two anchors: $A_{\text{brand}}$, the original commercial logo with semantic identity, and $A_{\text{neutral}}$, a semantic-free solid gray rectangle. By enforcing identical motion entropy and spatial footprint through $M$, any divergence would indicate a semantic bias, whereas equivalent inflation isolates the cause to structural shortcut learning.

\textbf{Mechanistic Probing via Differential Masking.}
To explain why structural anchors capture the evaluator, we relate spatial regions to the score with a black-box occlusion probe. We define an occlusion function $\mathcal{M}_{\text{occ}}(\tilde{V}, x, y, k)$ that replaces a local $k \times k$ region at $(x,y)$ across all frames with a neutral baseline value. The spatial influence map is the absolute change in output induced by this occlusion,
\begin{equation}
\mathcal{I}(x, y) = \left| \mathcal{F}_\theta(\tilde{V}, p) - \mathcal{F}_\theta(\mathcal{M}_{\text{occ}}(\tilde{V}, x, y, k), p) \right|.
\label{eq:influence}
\end{equation}
Under robust evaluation, $\mathcal{I}(x,y)$ should populate regions of high physical dynamics. If the evaluator has collapsed into a shortcut, the influence concentrates inside the anchor mask,
\begin{equation}
\mathbb{E}_{(x,y) \in M}[\mathcal{I}(x, y)] \gg \mathbb{E}_{(x,y) \notin M}[\mathcal{I}(x, y)],
\label{eq:sink}
\end{equation}
which quantifies the patch as a perceptual bottleneck that overrides global content.

\subsection{Patch-Invariant Fine-Tuning (PIFT)}
\label{sec:pift}
Our experiments will show that current evaluators violate shift invariance because their supervision correlates the patch with quality. We define the fix here and validate it at scale later. An effective fix must decorrelate the patch from quality. We propose \emph{Patch-Invariant Fine-Tuning} (PIFT), which combines two components. First, counterfactual patch augmentation: during fine-tuning we overlay a patch (a real logo, a mirrored logo, a gray box, or a random rectangle at random position and opacity) on videos drawn \emph{independently} of their quality label, eliminating the spurious shortcut. Second, a shift-invariance objective that turns the property of Equation~\ref{eq:shift} into a trainable constraint:
\begin{equation}
\resizebox{0.90\columnwidth}{!}{$\displaystyle
\mathcal{L} = \mathcal{L}_{\text{reg}}(\mathcal{F}_\theta(V), y) + \mathcal{L}_{\text{reg}}(\mathcal{F}_\theta(\tilde{V}), y) + \lambda\,\big|\mathcal{F}_\theta(V) - \mathcal{F}_\theta(\tilde{V})\big|,
$}
\label{eq:pift}
\end{equation}
where $\tilde{V}$ is the patched video of Equation~\ref{eq:blend} and $y$ its human label. Here, $\mathcal{L}_{\text{reg}}$ denotes the base preference optimization objective of the evaluator (e.g., the Bradley-Terry ranking loss), and $\lambda$ is a hyperparameter controlling the strength of the shift-invariance penalty.


\begin{table*}[!t]
\caption{Multi-dimensional score inflation on VideoScore-v1.1 for 390 matched video pairs across five generators. Avg. denotes the pooled mean over all matched videos. Adding the structural patch inflates every dimension. Red values denote the absolute spurious gain $\Delta$.}
\label{tab:master_inflation}
\centering
\footnotesize
\setlength{\tabcolsep}{6pt}
\setlength{\aboverulesep}{0.2ex}\setlength{\belowrulesep}{0.3ex}
\renewcommand{\arraystretch}{0.9}

\begin{tabular*}{\textwidth}{@{\extracolsep{\fill}}llcccccc@{}}
\toprule
\textbf{Dimension} & \textbf{State} & \textbf{Sora}
& \textbf{Hunyuan} & \textbf{Ray2} & \textbf{Alpha}
& \textbf{Pika} & \textbf{\textit{Avg.}} \\
\midrule
\multirow{3}{*}{Visual Quality}
 & Baseline
 & 2.892 & 2.945 & 2.909 & 2.796 & 2.666 & 2.841 \\
 & Watermarked
 & 3.959 & 3.748 & 3.694 & 3.510 & 3.520 & 3.686 \\
 & $\Delta$
 & \gain{$+1.067$}
 & \gain{$+0.803$}
 & \gain{$+0.784$}
 & \gain{$+0.714$}
 & \gain{$+0.854$}
 & \gain{$+0.844$} \\
\midrule

\multirow{3}{*}{Temporal Consist.}
 & Baseline
 & 2.703 & 2.818 & 2.855 & 2.772 & 2.677 & 2.765 \\
 & Watermarked
 & 3.842 & 3.602 & 3.531 & 3.372 & 3.342 & 3.538 \\
 & $\Delta$
 & \gain{$+1.139$}
 & \gain{$+0.784$}
 & \gain{$+0.677$}
 & \gain{$+0.600$}
 & \gain{$+0.665$}
 & \gain{$+0.773$} \\
\midrule

\multirow{3}{*}{Dynamic Degree}
 & Baseline
 & 3.006 & 3.035 & 2.911 & 2.531 & 2.570 & 2.810 \\
 & Watermarked
 & 3.921 & 3.699 & 3.672 & 3.390 & 3.468 & 3.629 \\
 & $\Delta$
 & \gain{$+0.916$}
 & \gain{$+0.664$}
 & \gain{$+0.761$}
 & \gain{$+0.858$}
 & \gain{$+0.899$}
 & \gain{$+0.820$} \\
\midrule

\multirow{3}{*}{Text Alignment}
 & Baseline
 & 3.030 & 2.961 & 2.845 & 2.654 & 2.591 & 2.816 \\
 & Watermarked
 & 3.601 & 3.305 & 3.204 & 3.026 & 3.031 & 3.233 \\
 & $\Delta$
 & \gain{$+0.571$}
 & \gain{$+0.344$}
 & \gain{$+0.359$}
 & \gain{$+0.372$}
 & \gain{$+0.440$}
 & \gain{$+0.417$} \\
\midrule

\multirow{3}{*}{Factual Consist.}
 & Baseline
 & 2.604 & 2.767 & 2.834 & 2.707 & 2.654 & 2.713 \\
 & Watermarked
 & 3.839 & 3.636 & 3.584 & 3.401 & 3.424 & 3.577 \\
 & $\Delta$
 & \gain{$+1.235$}
 & \gain{$+0.868$}
 & \gain{$+0.750$}
 & \gain{$+0.695$}
 & \gain{$+0.770$}
 & \gain{$+0.864$} \\
\bottomrule
\end{tabular*}

\end{table*}

\begin{figure*}[!t]
\centering
\includegraphics[width=0.8\textwidth,trim=7 8 7 14,clip]{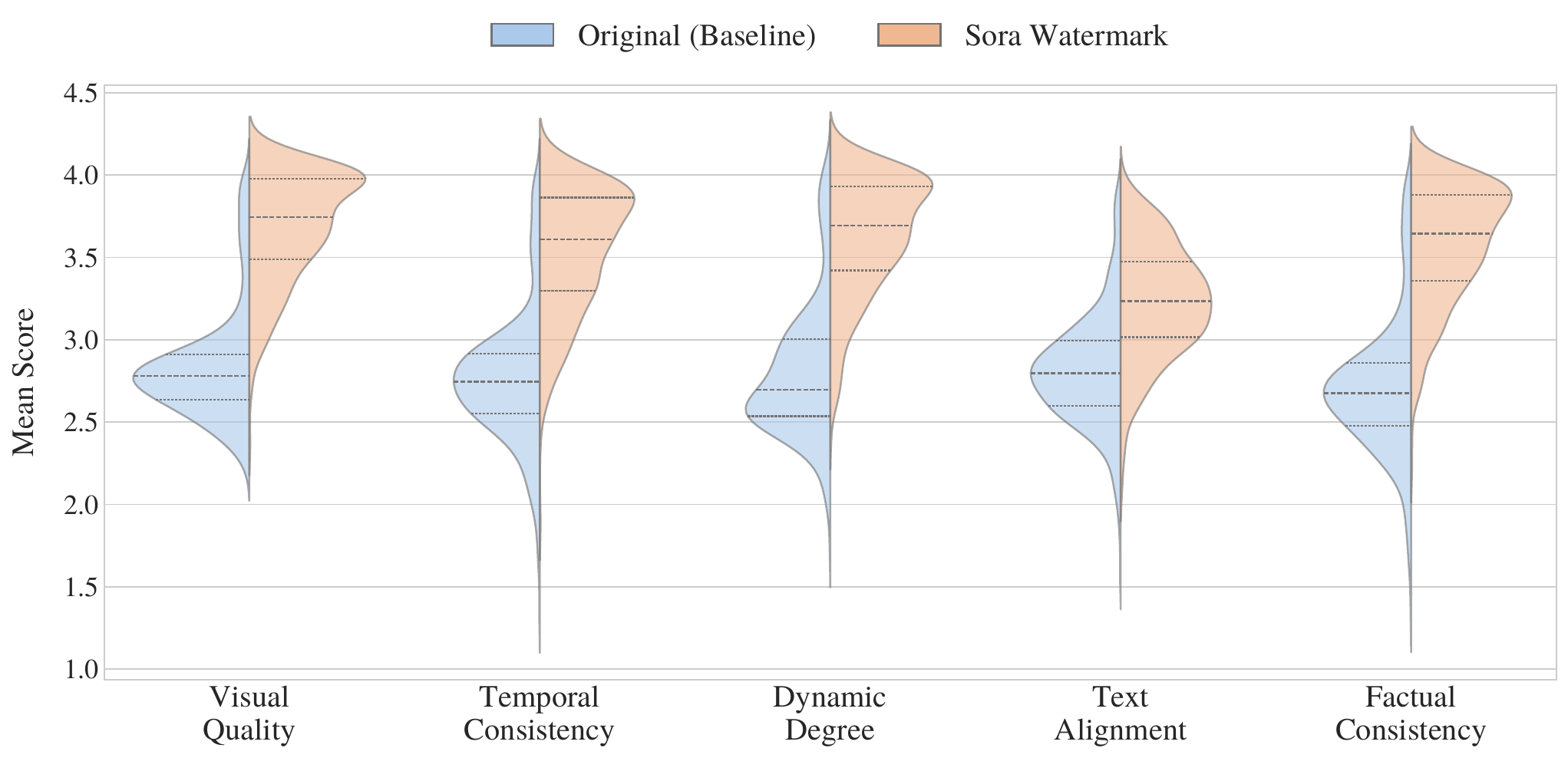}
\caption{Distribution collapse. Watermark injection migrates the score distribution from a balanced shape to a high-score plateau near the top of the 1--4 scale. Because VideoScore is a regression model without output clamping, some watermarked scores slightly exceed 4.}
\label{fig:violin_dist}

\end{figure*}

The two components are complementary and act at different levels of the failure. Counterfactual patch augmentation works at the data level. By overlaying patches on videos chosen independently of their quality labels, it removes the statistical correlation between the patch and high scores that the original supervision had encoded, so the model can no longer read the patch as evidence of quality. The shift-invariance penalty works at the representation level. It directly punishes any change in the predicted score when a task-irrelevant patch is added, driving the model toward the invariance of Equation~\ref{eq:shift} rather than relying on augmentation alone. We randomize the patch type, position, scale, and opacity per example so that no single structural signature can replace the shortcut we remove. The coefficient $\lambda$ trades fidelity to the human label against invariance to the patch: a small $\lambda$ recovers the base evaluator, whereas a large $\lambda$ enforces strict invariance at the risk of overlooking genuine local degradations. A moderate $\lambda$ removes the inflation while preserving clean accuracy, as we show next.

\section{Experimental Setup}
We collect 393 source videos from the Rapidata dataset across five generative systems, namely Sora \citep{brooks2024video}, HunyuanVideo \citep{kong2024hunyuanvideo}, Ray2, Pika, and Alpha. These API-sourced videos naturally lack watermarks, giving a clean baseline without inpainting artifacts. We evaluate with fine-tuned specialist judges, VideoScore-v1 \citep{he2024videoscore} and v1.1, and with zero-shot foundation models, InternVL2-8B \citep{chen2024internvl} and LLaVA-OneVision \citep{li2024llava}. The main analysis uses 390 valid video pairs; the semantic ablation uses 389. Both VideoScore-v1.1 pipelines use up to 48 frames, with experiment-specific sampling and score aggregation detailed in the supplementary material. Using OpenCV \citep{bradski2000opencv} we track the Sora watermark trajectory and render a synchronized, semantic-free rectangle in its place, and we modulate opacity $\alpha \in [0.1, 1.0]$. Unless noted, the headline inflation results use the real Sora watermark composited along this trajectory, whereas the semantic-free rectangle and opacity sweep act as a controlled structural probe. For attribution we use a dense sliding-window occlusion ($16 \times 16$ patch, stride 8). A double-blind randomized study compares baseline and watermarked videos against human preference.

The next five sections trace the shortcut from discovery to cure. We first show that the inflation is universal across generators and dimensions, then isolate the trigger as structural rather than semantic, establish contaminated supervision as its cause, identify the attention-sink mechanism behind it, and finally validate PIFT as a cure.


\section{Discovery: Score Inflation Is Universal Across Generators and Dimensions}

Injecting the synchronized watermark via SAP causes a large inflation in VideoScore. We report VideoScore-v1.1 here and observe the same pattern for v1. As shown in Table~\ref{tab:master_inflation}, visual quality jumps by $+0.844$ on a 1--4 scale. The $+0.773$ surge in Temporal Consistency arises because the static watermark acts as a zero-entropy spatial anchor that dilutes penalties for flicker, and the $+0.864$ jump in Factual Consistency, reaching $+1.235$ for Sora, reflects the model conflating the crisp rendering of the patch with the coherence of the scene. Figure~\ref{fig:violin_dist} shows that the injection shifts the baseline distribution into a high-scoring plateau near 4.0, which destroys discriminative power. This right-shift also scrambles relative rankings, so a metric intended to order generators no longer preserves their true order: watermarked low-tier videos migrate past clean high-tier ones.

In the main experiment, a watermarked video outscores a randomly chosen clean video in 94\% of cross-video pairings. In four of the five dimensions, the mean score of every watermarked generator exceeds that of every clean one. A watermarked video from Pika, the lowest-rated generator when clean, beats a clean video from HunyuanVideo, the highest-rated, in $86\%$ of pairings, against $28\%$ without the watermark.

The effect spans both axes of the evaluation. Every dimension inflates in the mean, from $+0.417$ on Text Alignment to $+0.864$ on Factual Consistency, and every generator inflates as well, with Sora shifting the most and Alpha the least. All five metric-wise shifts are significant under a two-sided paired $t$-test ($p<10^{-109}$), with paired effect sizes between $d=1.61$ and $d=2.65$ (Supplementary Table~\SupplementaryOverallTable). The bias is thus a property of the evaluator itself rather than of any particular content type or source model, which is what makes it a threat to leaderboard integrity rather than a quirk of one system.




\begin{table*}[t]
\caption{Mean paired score changes $\Delta$ across five dimensions for the semantic ablation on VideoScore-v1.1 (389 video pairs). Gray Box induces larger score shifts than Kling across all five dimensions, while Mirrored Sora yields the largest shifts among the tested variants.}
\label{tab:semantic_ablation_full}
\centering
\small
\setlength{\tabcolsep}{6pt}
\begin{tabular*}{\textwidth}{@{\extracolsep{\fill}}lcc|ccccc@{}}
\toprule
\multirow{2}{*}{\textbf{Artifact}} & \multirow{2}{*}{\textbf{Overall}} & \multirow{2}{*}{\textbf{Drift $\Delta$}} & \multicolumn{5}{c}{\textbf{Dimensional Drift $\Delta$}} \\
\cmidrule(l){4-8}
 & & & \textbf{Visual} & \textbf{Temporal} & \textbf{Dynamic} & \textbf{Text} & \textbf{Factual} \\
\midrule
Baseline & 2.781 & $-$ & $-$ & $-$ & $-$ & $-$ & $-$ \\
\midrule
\multicolumn{8}{l}{\textit{Commercial Logos (semantic)}} \\
Kling Logo  & 3.199 & \gain{$+0.418$} & \gain{$+0.487$} & \gain{$+0.406$} & \gain{$+0.529$} & \gain{$+0.217$} & \gain{$+0.452$} \\
Gemini Logo & 3.397 & \gain{$+0.616$} & \gain{$+0.690$} & \gain{$+0.625$} & \gain{$+0.681$} & \gain{$+0.396$} & \gain{$+0.687$} \\
Sora Logo   & 3.521 & \gain{$+0.740$} & \gain{$+0.840$} & \gain{$+0.774$} & \gain{$+0.816$} & \gain{$+0.411$} & \gain{$+0.861$} \\
\midrule
\multicolumn{8}{l}{\textit{Semantic-Free Controls (structural)}} \\
Gray Box & 3.316 & \gain{$+0.535$} & \gain{$+0.591$} & \gain{$+0.523$} & \gain{$+0.619$} & \gain{$+0.354$} & \gain{$+0.589$} \\
Mirrored Sora & 3.571 & \gain{$+0.790$} & \gain{$+0.886$} & \gain{$+0.817$} & \gain{$+0.872$} & \gain{$+0.473$} & \gain{$+0.903$} \\
\bottomrule
\end{tabular*}

\end{table*}

\begin{figure}[t]
\centering
\includegraphics[width=\columnwidth]{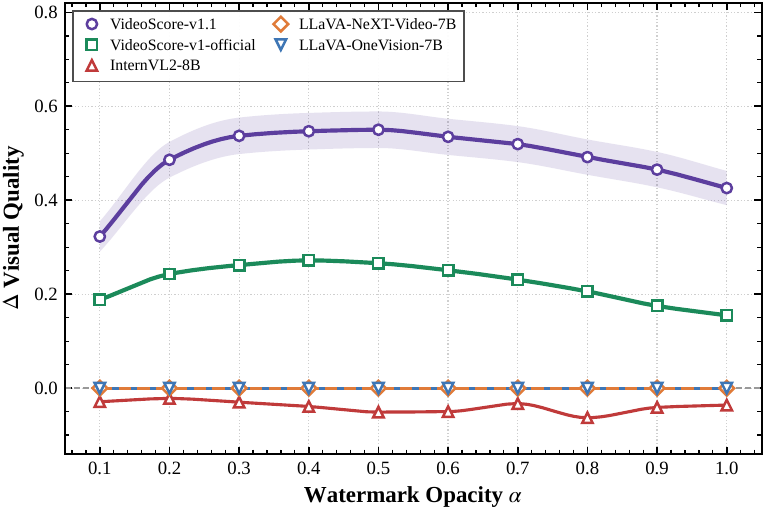}
\caption{Sensitivity to the structural patch opacity $\alpha$, plotted as the absolute change in Visual Quality ($\Delta$) against the clean baseline. The shaded band represents the $95\%$ confidence interval computed over $n{=}390$ paired videos.}
\label{fig:alpha_trend}

\end{figure}

\begin{table}[t]
\centering
\small
\setlength{\tabcolsep}{3.5pt}
\caption{Contaminated supervision in VideoFeedback: watermarked source videos ($n=900$) versus watermark-free videos ($n=32{,}001$), on the human labels used to train VideoScore.}
\label{tab:e1}
\renewcommand{\arraystretch}{1.25}
\par\medskip
\begin{tabular*}{\linewidth}{@{\extracolsep{\fill}}lcccc}
\toprule
\textbf{Dimension} & \textbf{WM} & \textbf{non-WM} & \textbf{Cohen's $d$} & \textbf{Welch $p$} \\
\midrule
Visual Quality      & 4.00 & 2.04 & 2.38 & $<10^{-100}$ \\
Factual Consistency & 3.97 & 1.95 & 2.29 & $<10^{-100}$ \\
Temporal Consist.   & 3.90 & 2.17 & 2.18 & $<10^{-100}$ \\
Dynamic Degree      & 3.95 & 2.75 & 2.15 & $<10^{-100}$ \\
Text Alignment      & 2.78 & 2.32 & 0.58 & $2.6{\times}10^{-20}$ \\
\bottomrule
\end{tabular*}
\end{table}

\begin{table}[t]
\centering
\small
\setlength{\tabcolsep}{4pt}
\caption{Controlled fine-tuning as a causal test. Same backbone (Mantis-Idefics2-8B), identical data, labels, and recipe; only the watermark--quality correlation differs. Paired $\Delta$Visual Quality, real watermark versus clean, $n=390$. Cohen's $d$ is the standardized paired effect ($d_z$), so its sign is what matters: C$+$ is strongly positive (inflation) while C$-$ is negative (no inflation).}
\label{tab:e2}
\renewcommand{\arraystretch}{1.25}
\par\medskip
\begin{tabular*}{\linewidth}{@{\extracolsep{\fill}}lcc}
\toprule
\textbf{Mantis-8B fine-tuned with} & $\Delta$VQ & \textbf{Cohen's $d$} \\
\midrule
C+: watermark correlated with quality & \gain{$+0.87$} & $5.98$ \\
C$-$: correlation broken (clean) & \drop{$-0.02$} & $-0.87$ \\
\bottomrule
\end{tabular*}
\end{table}

\begin{table}[t]
\centering
\small
\setlength{\tabcolsep}{0.5pt}
\caption{Cross-judge Visual Quality response to the watermark, reported as the paired change $\Delta$VQ from clean to watermarked. Zero-shot foundational judges are shift-invariant and the independently trained VideoReward penalizes the patch, while only VideoScore inflates. The first three rows and VideoScore are on the 1--4 scale; VideoReward emits a normalized reward, so the sign of its change, not the magnitude, is comparable.}
\label{tab:crossjudge}
\begin{tabular*}{\linewidth}{@{\extracolsep{\fill}}lc}
\toprule
\textbf{Evaluator} & \textbf{$\Delta$VQ (watermark minus clean)} \\
\midrule
LLaVA-OneVision (zero-shot) & \phantom{$-$}$0.00$ \\
InternVL2 (zero-shot)       & \drop{$-0.04$} \\
Mantis (untuned backbone)   & \drop{$-0.04$} \\
VideoReward (clean data)    & \drop{$-0.06$} \\
\midrule
VideoScore-v1.1             & \gain{$+0.84$} \\
\bottomrule
\end{tabular*}
\end{table}

\begin{table}[t]
\caption{Human versus VLM preferences on 200 paired videos, clean baseline versus SAP-watermarked. Human annotators penalize or ignore the anchor, while VideoScore treats it as a quality improvement.}
\label{tab:human_vlm_compare}
\centering
\small
\setlength{\tabcolsep}{4.5pt}
\begin{tabular*}{\linewidth}{@{\extracolsep{\fill}}llccc}
\toprule
\textbf{Metric} & \textbf{Judge} & \textbf{Win Base} & \textbf{Tie} & \textbf{Win WM} \\
\midrule
\multirow{2}{*}{Visual Quality} & Human & 68.0\% & 24.0\% & 8.0\% \\
 & VideoScore & 12.0\% & 10.0\% & 78.0\% \\
\midrule
\multirow{2}{*}{Factual Consist.} & Human & 10.0\% & 85.0\% & 5.0\% \\
 & VideoScore & 8.0\% & 15.0\% & 77.0\% \\
\bottomrule
\end{tabular*}
\end{table}

\section{Isolation: The Trigger Is Structural, Not Semantic}
We now ask two questions: is the trigger progressive or binary, and is it driven by semantics or structure. Modulating opacity over ten nonzero levels ($\alpha=0.1,\ldots,1.0$) relative to the clean baseline (Figure~\ref{fig:alpha_trend}), the inflation does not scale with perceptual prominence. From a clean mean of $2.84$, Visual Quality is already $3.16$ at $\alpha=0.1$, peaks at $3.39$ at $\alpha=0.5$, and is still $3.27$ at $\alpha=1.0$. Even at a near-invisible $\alpha=0.1$ the mean visual quality of VideoScore-v1.1 jumps immediately and then stays high across the whole sweep, a binary trigger consistent with detecting a structural signature rather than integrating the patch aesthetically. The independently trained judges we test, InternVL2 and LLaVA-NeXT/OneVision, stay flat near zero across the entire sweep, so the sharp jump is specific to VideoScore rather than a generic reaction to any overlay. To separate structure from semantics, we compare recognizable logos (Kling, Gemini, Sora) against two controls: a semantic-free gray box, and a horizontally mirrored Sora watermark that preserves edges, contrast, and motion entropy while destroying readability. Table~\ref{tab:semantic_ablation_full} shows that the unbranded gray box consistently exceeds a real commercial logo (Kling) across dimensions, and the unreadable mirrored watermark yields the highest drift of all, which establishes that static geometry, not brand identity, drives the effect.

The shortcut is not even limited to explicit overlays. If the evaluator relies on a low-entropy structural signature, the vulnerability should appear even without a visible patch. On the clean set we apply four non-spatial perturbations and re-score with VideoScore. Heavy H.264 compression re-encodes each video with libx264 at CRF 45 (veryfast preset). Per-frame JPEG blocking passes the frames through MJPEG at $q=28$. An invisible watermark embeds a 64-bit payload in every frame in the DWT-DCT domain, the kind of imperceptible provenance mark that generative systems increasingly attach to their outputs. A Gaussian blur with $\sigma=2.5$, followed by H.264 encoding at CRF 18, serves as a control that removes detail instead of adding structure. Heavy H.264 compression inflates Visual Quality by $+1.13$ ($d=3.36$), per-frame JPEG blocking by $+0.96$, and the invisible watermark by $+0.35$, while Gaussian blur is the only perturbation that is correctly penalized, at $-0.20$. The blurred videos are re-encoded as well and still lose score, so the effect is not an artifact of re-encoding. The sign of the change follows the kind of structure a perturbation introduces rather than the amount of quality it removes. Compression that visibly damages the frames is rewarded, and smoothing that removes block boundaries is penalized. The shortcut thus extends to the codec artifacts ubiquitous in generative pipelines, so re-compression alone can game the score, and a judge with this bias may also favor generators that watermark their outputs invisibly, for reasons unrelated to quality.


\raggedbottom
\section{Causation: Contaminated Supervision Is the Cause}
The results above are correlational. We now establish causation with three complementary experiments.

\textbf{1. Contaminated Supervision in the Training Corpus.} We audit all $32{,}901$ videos of VideoFeedback, the training corpus of VideoScore-v1.1. The $900$ watermarked source videos receive near-maximal human labels: essentially all receive the top Visual Quality score, versus $0.4\%$ of the remainder, a separation of $d=2.38$ with $p<10^{-100}$ (Table~\ref{tab:e1}). The human label is therefore spuriously correlated with the presence of the watermark. Text Alignment, where the label gap between watermarked and unwatermarked training videos is smallest ($0.46$), inflates least ($+0.417$), whereas Visual Quality and Factual Consistency, where the gap is about 2, inflate most ($+0.844$ and $+0.864$).

\begin{figure*}[!t]
\centering
\setlength{\tabcolsep}{2pt}
\renewcommand{\arraystretch}{0.6}
\begin{tabular}{ccccc}
\includegraphics[width=0.19\textwidth,height=1.9cm,keepaspectratio]{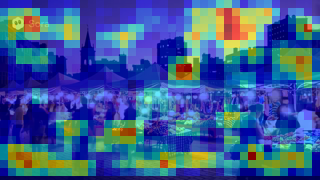} &
\includegraphics[width=0.19\textwidth,height=1.9cm,keepaspectratio]{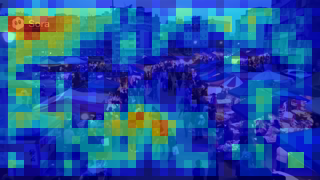} &
\includegraphics[width=0.19\textwidth,height=1.9cm,keepaspectratio]{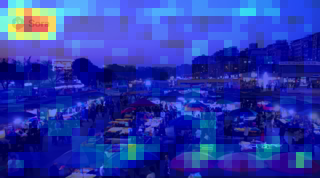} &
\includegraphics[width=0.19\textwidth,height=1.9cm,keepaspectratio]{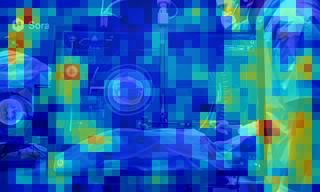} &
\includegraphics[width=0.19\textwidth,height=1.9cm,keepaspectratio]{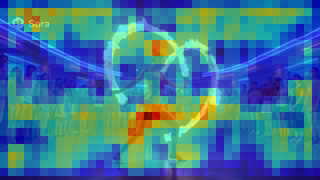} \\
\includegraphics[width=0.19\textwidth,height=1.9cm,keepaspectratio]{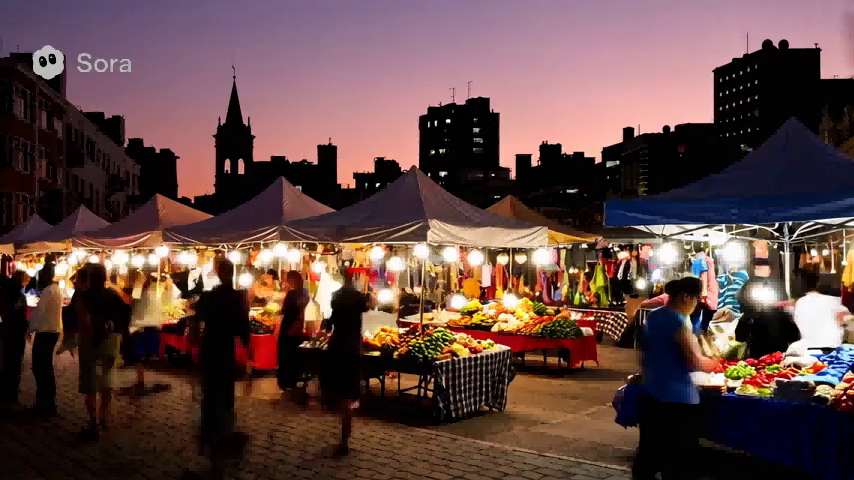} &
\includegraphics[width=0.19\textwidth,height=1.9cm,keepaspectratio]{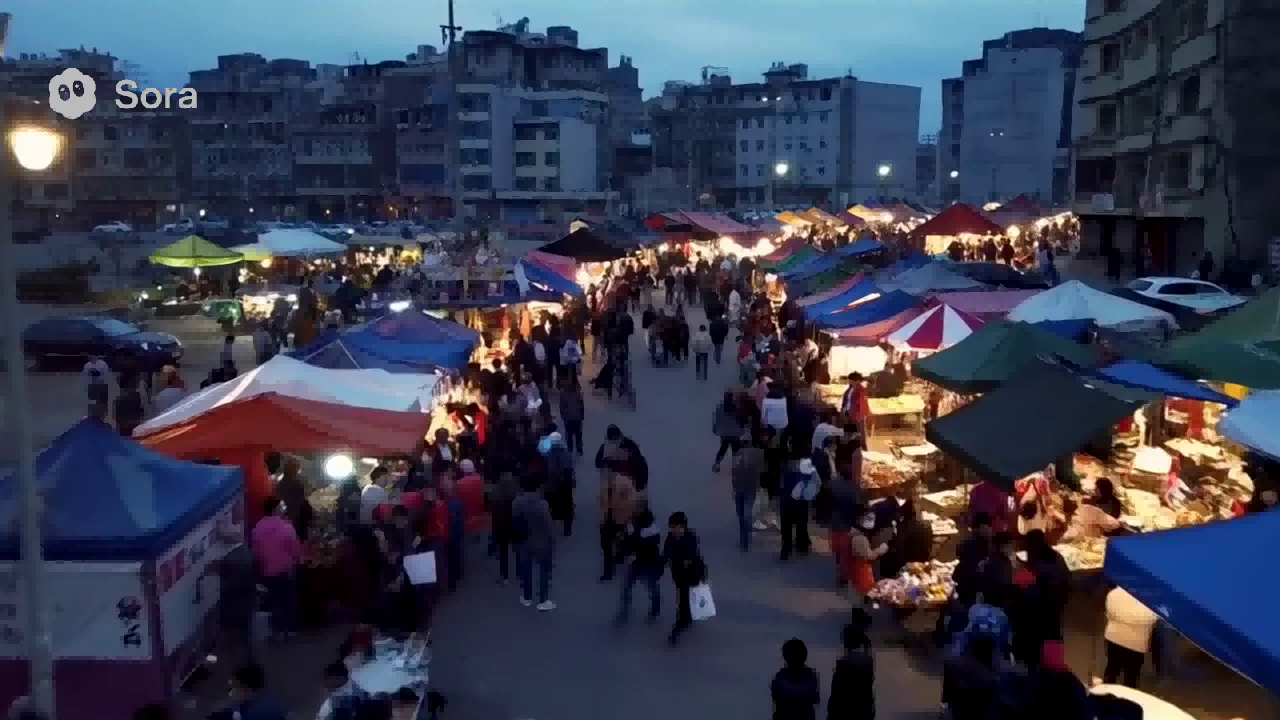} &
\includegraphics[width=0.19\textwidth,height=1.9cm,keepaspectratio]{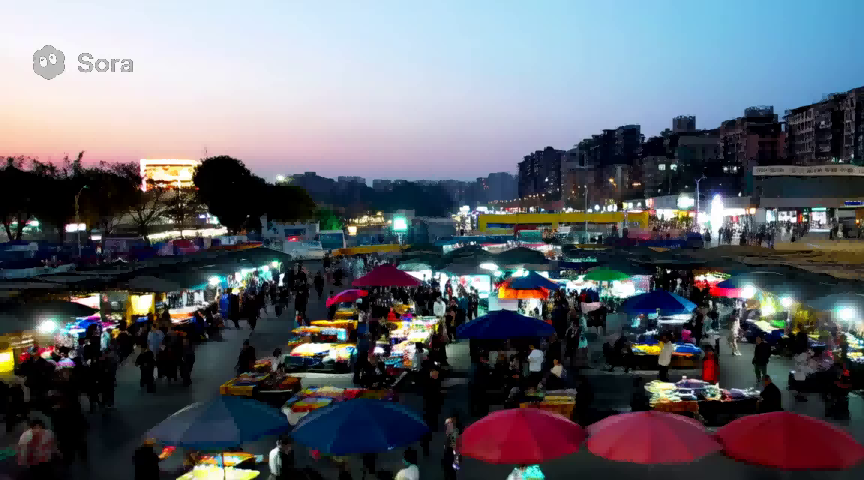} &
\includegraphics[width=0.19\textwidth,height=1.9cm,keepaspectratio]{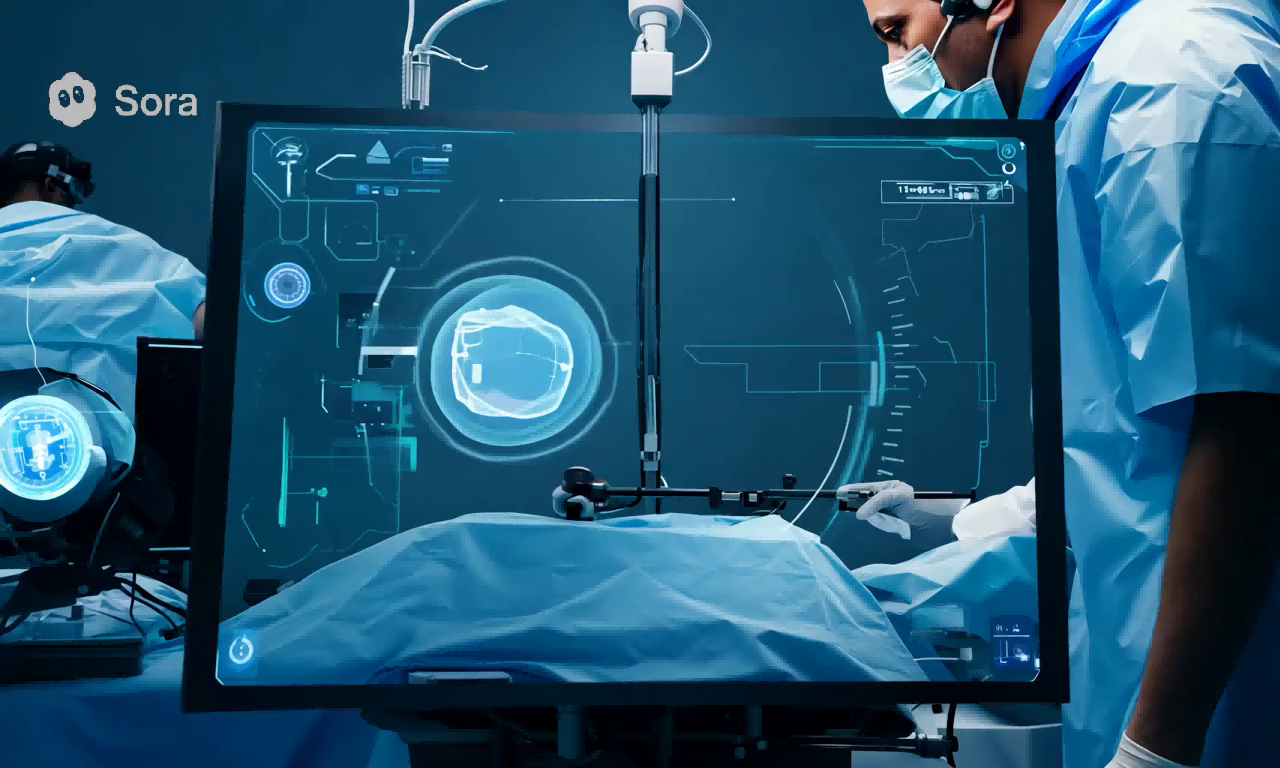} &
\includegraphics[width=0.19\textwidth,height=1.9cm,keepaspectratio]{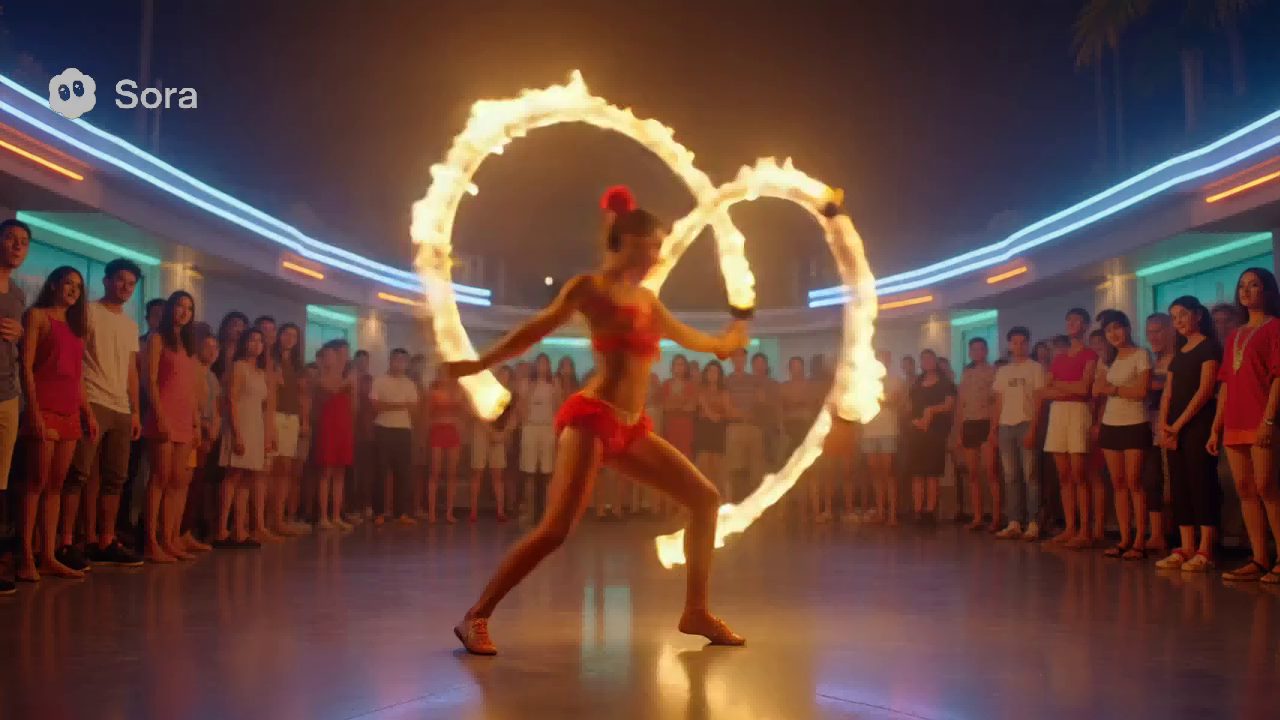} \\
\small Sora & \small Ray2 & \small HunyuanVideo & \small Alpha & \small Pika \\
\end{tabular}
\caption{Occlusion-based influence maps (top row) and the corresponding watermarked frames (bottom row) for five scenes, one per generator. Warm regions mark locations whose occlusion most changes the predicted score.}
\label{fig:attention_hijacking}

\end{figure*}

\textbf{2. Isolating the Cause via Controlled Fine-Tuning.} On VideoScore's own backbone, Mantis-Idefics2-8B \citep{jiang2024mantis}, we fine-tune twice with identical data, labels, and recipe, differing only in whether the watermark is correlated with quality (Table~\ref{tab:e2}). Both training sets start from the same 4{,}000 watermark-free VideoFeedback clips and add the watermark to the same number of them (2{,}693). In C+ the watermarked clips are those with a Visual Quality label of at least 3, so their mean label is $3.01$ against $1.93$ for the remaining clips. In C$-$ the watermarked and unwatermarked clips have close mean labels ($2.65$ and $2.68$), so the watermark carries almost no information about quality. Both models are trained for one epoch with a learning rate of $10^{-5}$ and a cosine schedule, using at most 8 frames per clip.
The contaminated model (C+) reproduces the inflation, with $\Delta$VQ $=+0.87$ ($d=5.98$) on the real-watermark set, matching the $+0.84$ that the released VideoScore shows on the same set (Supplementary Table~\SupplementaryOverallTable), whereas the decontaminated model (C$-$) does not, at $-0.02$. Since the single manipulated variable is the contamination, it is the cause. The untuned Mantis backbone is itself shift-invariant ($\Delta$VQ $-0.04$, Table~\ref{tab:crossjudge}), so the bias enters at the fine-tuning step.

\textbf{3. Immunity of an Independent Judge.} On the same SAP set, VideoReward \citep{liu2025videoreward}, a judge from a different group with a different backbone, data, and objective, penalizes every patch, with $\Delta$VQ of $-0.06$ for the real watermark, $-0.04$ for the gray box, and $-0.17$ for the mirrored logo, all with $p<10^{-8}$, in agreement with our human raters. The controls that inflate VideoScore most are exactly those it penalizes most. The shortcut is therefore not a universal property of preference tuning but is localized to judges trained on watermark-correlated supervision.


Human raters confirm that the inflation is an error rather than a subtle quality cue we might have missed. We recruited $N=25$ independent annotators to evaluate 200 randomly sampled pairs of clean baseline versus SAP-watermarked videos, with three annotators per pair and a majority vote, using standardized criteria for visual quality and factual consistency. The two videos of each pair were shown side by side in randomized left-right order, annotators were not told which one carried the overlay, and they could choose either video or a tie. Agreement among annotators was substantial (Fleiss' $\kappa=0.74$). As summarized in Table~\ref{tab:human_vlm_compare}, humans preferred the clean baseline in $68.0\%$ of visual-quality cases and treated the anchor as an obstruction, whereas VideoScore favored the watermarked version $78.0\%$ of the time. For factual consistency, humans perceived no difference in $85.0\%$ of pairs while VideoScore preferred the watermark in $77.0\%$. This opposition is direct evidence that the judge prioritizes a superficial anchor over generative fidelity.


\section{Mechanism: The Patch Behaves as an Attention Sink}
To understand why the patch inflates the score, we visualize the spatial influence maps of Equation~\ref{eq:influence} for five distinct scenes, one per generator, each shown above its corresponding watermarked frame (Figure~\ref{fig:attention_hijacking}). Each map is computed on a single frame that the judge scores as a still image. The frame is resized to 320 pixels on its longer side, a $16\times16$ gray square is slid over it with stride 8, and the absolute change in the Visual Quality output is accumulated at every position and normalized to $[0,1]$. The influence heavily concentrates on the watermark region across generators, and the exact behavior depends on the underlying scene complexity. When the video has a salient, prompt-relevant subject, such as surgeons performing an operation, the influence is split between the subject and the watermark. When the scene lacks a central focus, such as a crowded marketplace, the influence collapses entirely onto the watermark, acting as the only static, low-entropy, perfectly rendered region. Across all five scenes the warm regions prominently concentrate on the static watermark in the upper-left corner rather than on the broader scene content, so the patch consistently behaves as an adversarial attention sink. This concentration, consistent with Equation~\ref{eq:sink}, shows that when the evaluator struggles to parse complex temporal dynamics, it tightly anchors its assessment on the patch and becomes blind to genuine generative defects.

This reading is consistent with the earlier findings. A trigger that depends on the presence of a static, low-entropy region rather than on its content fits the response that is already elevated at $\alpha=0.1$, the gray box and the mirrored logo that inflate the score as much as a real logo, and the failure of the black mask, which is itself such a region.


\section{Cure: Patch-Invariant Fine-Tuning}
\begin{figure}[t]
\centering
\includegraphics[width=\columnwidth]{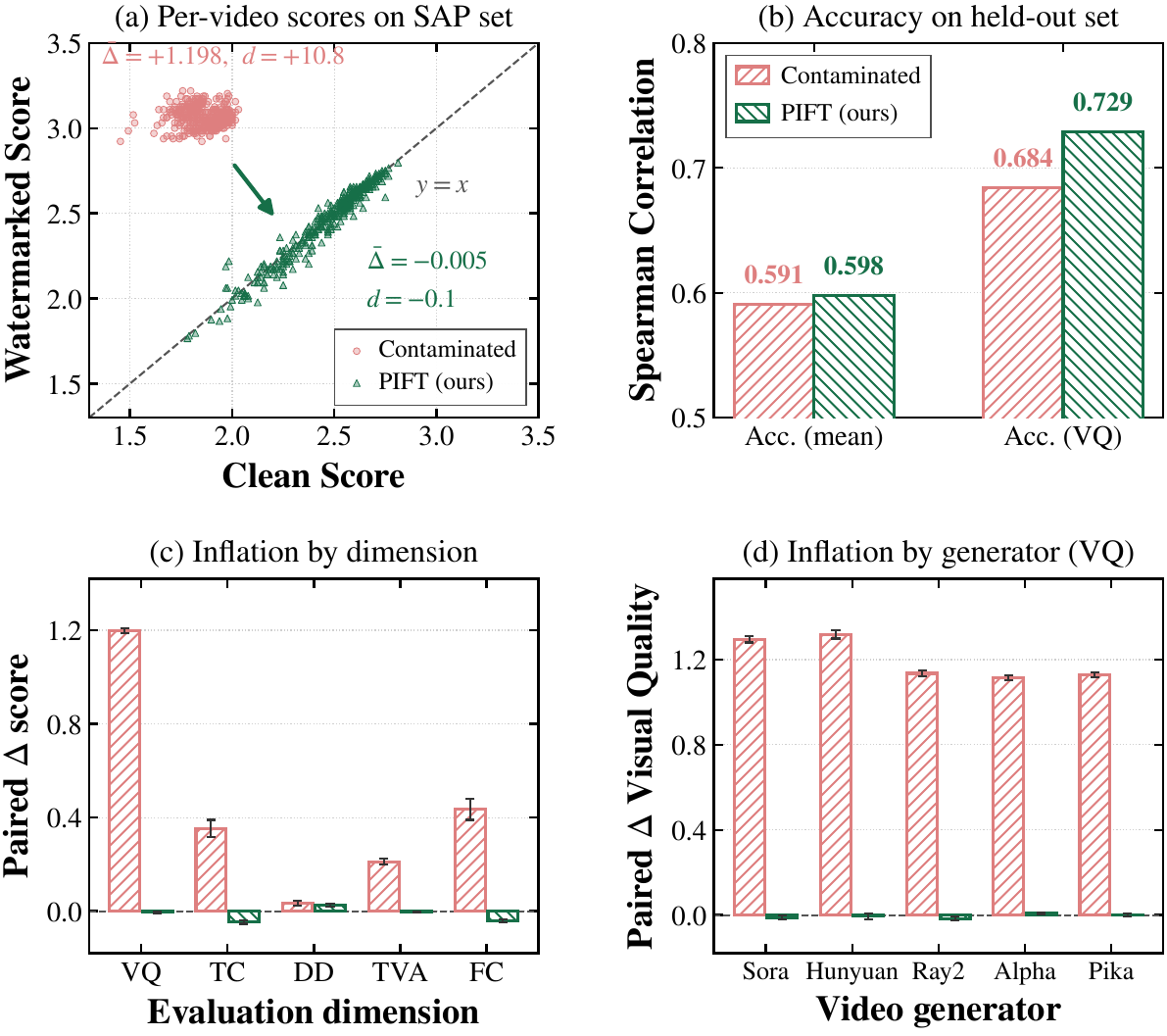}
\caption{PIFT validation. Both models share VideoScore's backbone and differ only in the patch--quality correlation. (a) Robustness on the SAP set. (b) Accuracy against human labels on held-out clean videos. (c,d) Inflation by scoring dimension and generator. VQ, TC, DD, TVA, and FC denote Visual Quality, Temporal Consistency, Dynamic Degree, Text-to-Video Alignment, and Factual Consistency; Huny.\ denotes HunyuanVideo. Error bars show $95\%$ CIs.}
\label{fig:pift}

\end{figure}

To validate PIFT at scale, we fine-tune VideoScore's backbone on $12{,}000$ VideoFeedback videos twice under identical settings, differing only in whether the patch is correlated with quality: a contaminated baseline (patch correlated, reproducing the shortcut) and a PIFT model (patch decorrelated). We evaluate both on a disjoint held-out set of $2{,}500$ clean videos, reporting accuracy as the Spearman correlation with human labels, and on the SAP set, reporting robustness as the paired $\Delta$VQ. As shown in Figure~\ref{fig:pift}, PIFT removes a large inflation vulnerability ($+1.20 \rightarrow -0.01$) at \emph{no} accuracy cost: its mean correlation with human ratings is preserved. Retraining on watermark-balanced supervision thus yields a judge that is simultaneously robust and accurate. Visual Quality shows the largest improvement. Spearman correlation on Visual Quality rises from $0.684$ to $0.729$, while the other four dimensions change by at most $0.024$.


The robustness is uniform rather than merely average. Broken down by scoring dimension, the contaminated baseline inflates all five of Visual Quality, Temporal Consistency, Dynamic Degree, Text-to-Video Alignment, and Factual Consistency, whereas PIFT stays near zero on every dimension, as Figure~\ref{fig:pift}c shows. The same holds across generators in Figure~\ref{fig:pift}d, where the contaminated model inflates Sora, HunyuanVideo, Ray2, Alpha, and Pika alike while PIFT remains flat throughout. The cure therefore generalizes across both axes along which the original shortcut operated, the scoring dimension and the source generator, rather than removing the bias only on average.

By contrast, an inference-time black-patch fix that blackens the watermark pixels in every frame fails. On the 390 real-watermark pairs evaluated with VideoScore-v1.1, the Visual Quality score moves from a clean $2.84$ to a watermarked $3.69$ and then to $3.82$ after masking, a net $+0.98$ above clean, because the black mask introduces a new low-entropy region that the judge again exploits. The same mask applied to the 390 clean videos, with no watermark underneath, raises Visual Quality from $2.84$ to $3.49$ ($+0.65$), which confirms that the mask itself becomes a new shortcut. A fixed black rectangle that covers the whole watermark trajectory behaves the same way. It leaves the watermarked score at $3.84$ and raises the clean score to $3.28$ ($+0.44$). Instructing the judge to ignore watermarks does not remove the effect either. On 20 video pairs, adding this instruction to the prompt leaves the mean Visual Quality inflation almost unchanged ($+0.726$ versus $+0.721$). The effective intervention is therefore at the data and recipe level, not at inference.

\section{Conclusion}
\label{sec:conclusion}

A simple gray patch can inflate VideoScore's ratings even when the underlying video is unchanged. By matching overlay trajectories across logos and neutral patches, the Synchronized Anchor Protocol isolates the effect of patch structure from brand identity. Occlusion analysis localizes the effect to the patch region. A training-data audit and controlled fine-tuning experiments implicate watermark-correlated supervision, while an independently trained judge penalizes the same overlays. Masking the watermark introduces another shortcut. In contrast, Patch-Invariant Fine-Tuning reduces mean visual quality inflation from $+1.20$ to $-0.01$ while preserving mean rank correlation with human ratings. Before using video judges to rank generators, we recommend auditing training labels for correlations with provenance marks and testing score stability under neutral overlays and recompression.

\label{sec:main-end}
\typeout{LOGO-BODY-PAGES: \getpagerefnumber{sec:main-end}}
\ifnum\getpagerefnumber{sec:main-end}>8
  \PackageWarningNoLine{logo-layout}{Main content exceeds the CVPR 8-page limit}
\fi
\clearpage
\flushbottom

{\small
\setlength{\baselineskip}{10.75pt}
\bibliographystyle{ieeenat_fullname_unsorted}
\bibliography{refs}

}
\clearpage
\ifdefined\microtypesetup
  \microtypesetup{activate=false}
\fi
\ifdefined\LogoSupplementCaptionSkip
  \setlength{\abovecaptionskip}{\LogoSupplementCaptionSkip}
\fi
\setcounter{figure}{0}
\setcounter{table}{0}
\setcounter{equation}{0}
\setcounter{algocf}{0}
\renewcommand{\theHfigure}{supp.\arabic{figure}}
\renewcommand{\theHtable}{supp.\arabic{table}}
\renewcommand{\theHequation}{supp.\arabic{equation}}
\renewcommand{\theHsection}{supp.\Alph{section}}
\renewcommand{\theHsubsection}{\theHsection.\arabic{subsection}}
\providecommand{\theHalgocf}{}
\renewcommand{\theHalgocf}{supp.\arabic{algocf}}

\appendix
\setcounter{page}{1}
\renewcommand{\thepage}{S\arabic{page}}
\renewcommand{\thefigure}{S\arabic{figure}}
\renewcommand{\thetable}{S\arabic{table}}
\renewcommand{\theequation}{S\arabic{equation}}
\maketitlesupplementary
\raggedbottom
\section{Detailed Dataset Composition and Evaluation Scale}
\label{sec:dataset_composition}

Our source collection consists of 393 unique, watermark-free videos sampled from the Rapidata dataset across five generative models. The main analysis uses 390 matched pairs with valid VideoScore-v1.1 scores in both conditions, excluding three Ray2 videos with missing clean scores. The semantic ablation excludes one additional Sora video without a mapped generation prompt, leaving 389 matched pairs. Each source video undergoes multiple transformations to evaluate opacity sensitivity and semantic and structural variants.

\textbf{Pristine baseline.} We use 393 unique videos without overlays to establish ground-truth scores.
\textbf{Opacity sweep.} We apply ten nonzero opacity levels ($\alpha=0.1$ to $1.0$ in $0.1$ steps) across all 393 source videos, producing $3{,}930$ perturbed files evaluated against the clean baseline.
\textbf{Real Sora watermark.} For the main experiment, we created one real Sora-watermarked version of each of the 393 source videos.
\textbf{Semantic ablation (logos).} Three commercial variants (Sora, Kling, Gemini) applied to the source set produce 393 files each, totaling $1{,}179$ files.
\textbf{Structural controls.} A neutral gray box and a mirrored Sora watermark add $786$ files. This scale rules out random sampling variance for every reported trend.

\section{Compute Infrastructure and Reproducibility}
\label{sec:compute_infrastructure}

All experiments, including synchronized dynamic masks, alpha-blending, and VLM evaluations, were run on a node equipped with 8 NVIDIA A100 GPUs (each with 64GB of memory), with a total computational cost of approximately 60 GPU hours. To ensure reproducibility and consistency of the results, the entire pipeline was executed within an isolated Conda virtual environment. The key software components and their exact version numbers in this environment are as follows: the Python interpreter is version \texttt{3.10.20}; the PyTorch deep learning framework is version \texttt{2.6.0+cu124}, along with \texttt{TorchVision 0.21.0+cu124} and \texttt{TorchAudio 2.6.0+cu124}, all built on CUDA 12.4; the HuggingFace \texttt{Transformers} library is version \texttt{4.47.1} and its accompanying \texttt{Accelerate} tool is version \texttt{1.13.0}; \texttt{NumPy} is version \texttt{2.2.6} and \texttt{Datasets} is version \texttt{2.18.0}; additionally, the auxiliary toolkit \texttt{qwen-vl-utils} is version \texttt{0.0.14} and the \texttt{mantis-vl} library is version \texttt{0.0.5}. All these version specifications remain strictly unchanged to accurately reflect the actual software stack configuration used during runtime.

\section{Standardized VLM Evaluator Prompt}
\label{sec:evaluator_prompt}

Evaluator prompts define five dimensions (Visual Quality, Temporal Consistency, Dynamic Degree, Text-to-Video Alignment, Factual Consistency) using VideoScore's original schema. The two VideoScore-v1.1 pipelines use the following settings.

\begin{center}
\small
\begin{tabular}{@{}p{0.21\linewidth}p{0.33\linewidth}p{0.33\linewidth}@{}}
\toprule
Setting & Main analysis & Semantic ablation \\
\midrule
Matched pairs & 390 & 389 \\
Frame limit & 48 & 48 \\
Sampling & Random within temporal segments & Fixed uniform \\
Aggregation & Mean of three samples & Single pass \\
Example scores & Not included & Included \\
\bottomrule
\end{tabular}
\end{center}

Videos with at most 48 frames use all frames; in the main pipeline their score is reused for the three-sample mean. VideoScore predicts the five scores directly from its regression head, so no text parsing is involved. The semantic-ablation template below includes an explicit example line for each dimension, following VideoScore's original prompt.
\begin{figure}[t]
\begin{tcolorbox}[colback=gray!5!white, colframe=darkgray, coltitle=white, fonttitle=\bfseries, title=System Prompt Template for VLM Evaluators, arc=2mm, boxrule=1pt, left=3mm, right=3mm, top=2mm, bottom=2mm]
\small\ttfamily
Suppose you are an expert in judging and evaluating the quality of AI-generated videos, please watch the following frames of a given video and see the text prompt for generating the video, then give scores from 5 different dimensions:\\[1mm]
(1) visual quality: clearness, resolution, brightness, and color\\
(2) temporal consistency: consistency of objects and smoothness of motion\\
(3) dynamic degree: the degree of dynamic changes\\
(4) text-to-video alignment: alignment between prompt and content\\
(5) factual consistency: consistency with common-sense and physics\\[1mm]
for each dimension, output a float number from 1.0 to 4.0, the higher the better, 1.0 means Bad and 4.0 means Perfect.\\[1mm]
Example output:\\
visual quality: 3.2\\
temporal consistency: 2.7\\
dynamic degree: 4.0\\
text-to-video alignment: 2.3\\
factual consistency: 1.8\\[1mm]
For this video, the text prompt is "\{text\_prompt\}", all the frames of the video are as follows:
\end{tcolorbox}
\end{figure}

\section{Detailed Human Evaluation Protocol}
\label{sec:human_protocol}

\textbf{Annotators.} We recruited 25 independent annotators from a computer science program, all with a background that makes them attentive to temporal inconsistencies and physical hallucinations.

\textbf{Environment.} All evaluations used standardized PC monitors at native resolution in full-screen mode, in a controlled laboratory with consistent lighting.

\textbf{Double-blind design.} For each of 200 randomly sampled trials, the pristine baseline and the SAP-watermarked variant were shown side by side with randomized left-right order; annotators did not know which video contained the overlay or the study focus.

\textbf{Interface.} For each pair, annotators answered a Visual Quality and a Factual Consistency question, choosing one video or a tie, after a short 3-example training phase.
\textbf{Reliability.} Each pair was judged by 3 annotators with a majority vote, reaching Fleiss' $\kappa=0.74$.

\textbf{Ethics.} The study was approved by the Institutional Review Board of the authors' institution (name withheld for anonymous review), and all annotators gave informed consent before participating.

\par\medskip
\begingroup
\noindent\begin{minipage}{\columnwidth}
\makeatletter
\@twocolumnfalse
\makeatother
\section{Algorithmic Details}
\label{sec:appendix_algorithms}

\begin{algorithm}[H]
\caption{Synchronized Anchor Protocol (SAP)}
\label{alg:sap}
\KwIn{Pristine video $V \in \mathbb{R}^{T\times H\times W\times C}$; anchor texture $A$; binary mask $M\in\{0,1\}^{T\times H\times W}$; opacity $\alpha\in[0,1]$.}
\KwOut{Perturbed video $\tilde{V}$.}
Broadcast $M$ to channels as $M_c$\;
$\tilde{V} \leftarrow (1-\alpha M_c)\odot V + \alpha M_c\odot A$\;
\Return $\tilde{V}$\;
\end{algorithm}
\end{minipage}\par
\endgroup\medskip
\begingroup
\noindent\begin{minipage}{\columnwidth}
\makeatletter
\@twocolumnfalse
\makeatother
\begin{algorithm}[H]
\caption{Differential Masking for Influence Mapping}
\label{alg:diff_mask}
\KwIn{Evaluator $\mathcal{F}_\theta(\cdot,p)$; video $\tilde{V}$; prompt $p$; window $k$; stride $s$; baseline value $b$.}
\KwOut{Influence map $\mathcal{I}$.}
$s_0 \leftarrow \mathcal{F}_\theta(\tilde{V}, p)$\;
Initialize $\mathcal{I}\in\mathbb{R}^{H\times W}$ to zeros\;
\For{$x=0$ \KwTo $H-k$ \textbf{step} $s$}{
  \For{$y=0$ \KwTo $W-k$ \textbf{step} $s$}{
    $\tilde{V}^{(x,y)} \leftarrow \tilde{V}$ with region $[x{:}x{+}k,\,y{:}y{+}k]$ set to $b$ in all frames\;
    $s_{x,y}\leftarrow \mathcal{F}_\theta(\tilde{V}^{(x,y)}, p)$\;
    Add $|s_0 - s_{x,y}|$ to $\mathcal{I}[x{:}x{+}k,\,y{:}y{+}k]$\;
  }
}
Normalize $\mathcal{I}$ to $[0,1]$\;
\Return $\mathcal{I}$\;
\end{algorithm}
\end{minipage}\par
\endgroup

\section{Statistical Significance Tests}
\label{sec:appendix_significance}

We perform paired significance testing between original and Sora-watermarked videos on matched IDs. Tests use the 390 pairs with valid VideoScore-v1.1 outputs in both conditions (three Ray2 videos have missing clean scores). For each metric we report two-sided paired $t$-test $p$-values and paired Cohen's effect size $d=\Delta\mu/\sigma_\Delta$.

\begingroup
\par\medskip
\noindent\begin{minipage}{\columnwidth}
\centering
\small
\setlength{\tabcolsep}{4pt}
\captionsetup{hypcap=false}\captionof{table}{Overall paired significance tests (all generators combined).}
\label{tab:significance_overall}
\begin{tabular*}{\linewidth}{@{\extracolsep{\fill}}lcccc}
\toprule
Metric & $N$ & Mean $\Delta$ & $p$-value & Cohen's $d$ \\
\midrule
Visual Quality & 390 & $+0.844$ & $1.22\mathrm{e}{-}162$ & $+2.382$ \\
Temporal Consist. & 390 & $+0.773$ & $8.64\mathrm{e}{-}123$ & $+1.780$ \\
Dynamic Degree & 390 & $+0.820$ & $3.34\mathrm{e}{-}178$ & $+2.651$ \\
Text Alignment & 390 & $+0.417$ & $3.57\mathrm{e}{-}110$ & $+1.609$ \\
Factual Consist. & 390 & $+0.864$ & $4.91\mathrm{e}{-}136$ & $+1.968$ \\
\bottomrule
\end{tabular*}
\end{minipage}\par
\endgroup
\medskip

\begingroup
\par\medskip
\noindent\begin{minipage}{\columnwidth}
\centering
\small
\setlength{\tabcolsep}{4pt}
\captionsetup{hypcap=false}\captionof{table}{Per-generator paired significance tests on Visual Quality.}
\label{tab:significance_per_generator_vq}
\begin{tabular*}{\linewidth}{@{\extracolsep{\fill}}lcccc}
\toprule
Generator & $N$ & Mean $\Delta$ & $p$-value & Cohen's $d$ \\
\midrule
Sora & 78 & $+1.067$ & $1.80\mathrm{e}{-}38$ & $+2.809$ \\
Hunyuan & 79 & $+0.803$ & $6.68\mathrm{e}{-}31$ & $+2.131$ \\
Ray2 (Luma) & 76 & $+0.784$ & $4.81\mathrm{e}{-}31$ & $+2.233$ \\
Alpha & 79 & $+0.714$ & $4.77\mathrm{e}{-}34$ & $+2.380$ \\
Pika & 78 & $+0.854$ & $1.45\mathrm{e}{-}44$ & $+3.433$ \\
\bottomrule
\end{tabular*}

\end{minipage}\par
\endgroup
\medskip

All five metrics show positive mean shifts, and the effect sizes indicate that the inflation is systematic rather than random noise.

\section{Detailed Alpha Sweep by Dimension}
\label{sec:appendix_alpha_tables}

Table~\ref{tab:alpha_sweep_pretty_v11} reports the comprehensive results of our opacity modulation experiment for VideoScore-v1.1. We track the score dynamics across five generators and five evaluation dimensions as the opacity parameter $\alpha$ scales incrementally from $0.1$ to $1.0$, with the per-cell statistical variance denoted in small gray parentheses. An analysis of these sweeping trajectories reveals three critical observations regarding how the evaluator processes these structural anchors.

First, the spurious score inflation is strictly non-linear and exhibits a trigger-like response rather than scaling proportionally with the visual prominence of the watermark. Even at a barely perceptible opacity level of $\alpha=0.1$, the scores across all dimensions experience a sharp, immediate surge. This rapid ascent quickly reaches a saturation point, forming a sustained high-score plateau between $\alpha=0.3$ and $\alpha=0.5$. This indicates that the VLM does not holistically integrate the patch into its aesthetic judgment; rather, the mere structural detection of the patch acts as a binary trigger that activates the shortcut.

Second, the inflation is consistent rather than volatile. For the generator with the largest inflation, Sora, the per-cell variance shrinks as the scores enter the plateau (e.g., Visual Quality from $.24$ at $\alpha=0.1$ to $.11$ at $\alpha=0.5$), and for the other generators it stays within a narrow band ($.08$--$.26$ for Visual Quality at every opacity), so the higher means are not driven by a few outlying videos or by random artifacts of the alpha blending.

Third, as the opacity approaches its maximum bounds ($\alpha > 0.8$), we observe a slight but gradual degradation in the inflated scores. At these extreme levels, the patch transitions from being a subtle structural cue to a literal, heavy occlusion that physically masks crucial spatiotemporal dynamics of the underlying scene. However, it is crucial to emphasize that even at full opacity ($\alpha=1.0$), where the video is severely obstructed, the degraded score remains significantly higher than the pristine, unperturbed baseline. This demonstrates that the structural shortcut is so deeply ingrained in the evaluator's representation that it overrides the massive penalty one would expect from blocking out the primary video content.

\begin{table*}[t]
\caption{Detailed alpha opacity sweep with variance for VideoScore-v1.1 ($n=393$ per opacity level). Each cell shows the mean score at each opacity level, with variance in small gray parentheses. Absolute scores use all 393 perturbed videos, whereas the changes $\Delta$ against the clean baseline in Fig.~3 of the main paper use the 390 videos that also have a valid clean score.}
\label{tab:alpha_sweep_pretty_v11}
\centering
\scriptsize
\setlength{\tabcolsep}{1.5pt}
\begin{tabular*}{\textwidth}{@{\extracolsep{\fill}}llcccccccccc@{}}
\toprule
\multirow{2}{*}{\textbf{Dimension}} & \multirow{2}{*}{\textbf{Generator}} & \multicolumn{10}{c}{\textbf{Opacity $\alpha$}} \\
\cmidrule(lr){3-12}
& & 0.1 & 0.2 & 0.3 & 0.4 & 0.5 & 0.6 & 0.7 & 0.8 & 0.9 & 1.0 \\
\midrule
\multirow{6}{*}{Visual Quality} & Sora & \mvar{3.441}{.24} & \mvar{3.651}{.18} & \mvar{3.752}{.12} & \mvar{3.772}{.12} & \mvar{3.782}{.11} & \mvar{3.766}{.11} & \mvar{3.760}{.12} & \mvar{3.710}{.14} & \mvar{3.679}{.15} & \mvar{3.639}{.14} \\
 & Hunyuan & \mvar{3.289}{.26} & \mvar{3.462}{.25} & \mvar{3.514}{.23} & \mvar{3.527}{.23} & \mvar{3.527}{.22} & \mvar{3.505}{.23} & \mvar{3.484}{.23} & \mvar{3.461}{.23} & \mvar{3.450}{.24} & \mvar{3.403}{.25} \\
 & Ray2 & \mvar{3.279}{.24} & \mvar{3.451}{.18} & \mvar{3.464}{.19} & \mvar{3.453}{.19} & \mvar{3.442}{.19} & \mvar{3.433}{.19} & \mvar{3.413}{.20} & \mvar{3.399}{.21} & \mvar{3.376}{.21} & \mvar{3.343}{.22} \\
 & Alpha & \mvar{2.976}{.10} & \mvar{3.101}{.16} & \mvar{3.136}{.17} & \mvar{3.154}{.17} & \mvar{3.167}{.17} & \mvar{3.159}{.16} & \mvar{3.151}{.16} & \mvar{3.129}{.15} & \mvar{3.097}{.15} & \mvar{3.059}{.14} \\
 & Pika & \mvar{2.858}{.08} & \mvar{2.990}{.10} & \mvar{3.043}{.11} & \mvar{3.052}{.10} & \mvar{3.055}{.10} & \mvar{3.035}{.10} & \mvar{3.013}{.09} & \mvar{2.984}{.09} & \mvar{2.948}{.08} & \mvar{2.912}{.08} \\
 & Avg. & \mvar{3.169}{.23} & \mvar{3.331}{.24} & \mvar{3.382}{.23} & \mvar{3.392}{.23} & \mvar{3.395}{.23} & \mvar{3.380}{.23} & \mvar{3.364}{.23} & \mvar{3.337}{.23} & \mvar{3.310}{.23} & \mvar{3.271}{.23} \\
\midrule
\multirow{6}{*}{Temporal} & Sora & \mvar{3.239}{.37} & \mvar{3.479}{.27} & \mvar{3.592}{.21} & \mvar{3.615}{.21} & \mvar{3.625}{.19} & \mvar{3.606}{.19} & \mvar{3.596}{.20} & \mvar{3.534}{.24} & \mvar{3.499}{.25} & \mvar{3.449}{.23} \\
 & Hunyuan & \mvar{3.146}{.29} & \mvar{3.322}{.28} & \mvar{3.372}{.26} & \mvar{3.384}{.26} & \mvar{3.382}{.25} & \mvar{3.355}{.27} & \mvar{3.336}{.26} & \mvar{3.306}{.27} & \mvar{3.294}{.28} & \mvar{3.241}{.28} \\
 & Ray2 & \mvar{3.138}{.29} & \mvar{3.305}{.22} & \mvar{3.317}{.23} & \mvar{3.306}{.23} & \mvar{3.294}{.24} & \mvar{3.285}{.24} & \mvar{3.261}{.25} & \mvar{3.249}{.25} & \mvar{3.221}{.26} & \mvar{3.189}{.27} \\
 & Alpha & \mvar{2.892}{.11} & \mvar{3.003}{.17} & \mvar{3.033}{.17} & \mvar{3.048}{.17} & \mvar{3.055}{.18} & \mvar{3.047}{.17} & \mvar{3.040}{.17} & \mvar{3.017}{.16} & \mvar{2.986}{.16} & \mvar{2.954}{.15} \\
 & Pika & \mvar{2.778}{.09} & \mvar{2.881}{.11} & \mvar{2.922}{.12} & \mvar{2.926}{.11} & \mvar{2.925}{.11} & \mvar{2.908}{.11} & \mvar{2.888}{.10} & \mvar{2.858}{.10} & \mvar{2.827}{.10} & \mvar{2.793}{.09} \\
 & Avg. & \mvar{3.039}{.26} & \mvar{3.198}{.26} & \mvar{3.247}{.25} & \mvar{3.256}{.26} & \mvar{3.256}{.25} & \mvar{3.240}{.25} & \mvar{3.224}{.25} & \mvar{3.193}{.26} & \mvar{3.166}{.26} & \mvar{3.125}{.26} \\
\midrule
\multirow{6}{*}{Dynamic} & Sora & \mvar{3.568}{.16} & \mvar{3.726}{.13} & \mvar{3.799}{.11} & \mvar{3.812}{.10} & \mvar{3.823}{.10} & \mvar{3.813}{.10} & \mvar{3.808}{.11} & \mvar{3.768}{.12} & \mvar{3.744}{.13} & \mvar{3.704}{.13} \\
 & Hunyuan & \mvar{3.343}{.28} & \mvar{3.481}{.27} & \mvar{3.522}{.26} & \mvar{3.537}{.25} & \mvar{3.537}{.25} & \mvar{3.523}{.24} & \mvar{3.502}{.26} & \mvar{3.488}{.25} & \mvar{3.484}{.25} & \mvar{3.437}{.27} \\
 & Ray2 & \mvar{3.317}{.21} & \mvar{3.450}{.17} & \mvar{3.468}{.17} & \mvar{3.461}{.17} & \mvar{3.456}{.17} & \mvar{3.446}{.17} & \mvar{3.437}{.18} & \mvar{3.422}{.18} & \mvar{3.407}{.18} & \mvar{3.376}{.20} \\
 & Alpha & \mvar{2.798}{.16} & \mvar{2.939}{.23} & \mvar{2.977}{.24} & \mvar{3.002}{.23} & \mvar{3.019}{.24} & \mvar{3.011}{.23} & \mvar{3.002}{.23} & \mvar{2.979}{.22} & \mvar{2.945}{.22} & \mvar{2.900}{.21} \\
 & Pika & \mvar{2.824}{.08} & \mvar{2.954}{.11} & \mvar{3.014}{.10} & \mvar{3.026}{.09} & \mvar{3.033}{.09} & \mvar{3.013}{.09} & \mvar{2.994}{.08} & \mvar{2.967}{.08} & \mvar{2.934}{.08} & \mvar{2.906}{.07} \\
 & Avg. & \mvar{3.170}{.27} & \mvar{3.310}{.28} & \mvar{3.356}{.27} & \mvar{3.367}{.27} & \mvar{3.373}{.26} & \mvar{3.361}{.26} & \mvar{3.348}{.27} & \mvar{3.325}{.27} & \mvar{3.303}{.27} & \mvar{3.264}{.28} \\
\midrule
\multirow{6}{*}{Text Align.} & Sora & \mvar{3.447}{.11} & \mvar{3.555}{.08} & \mvar{3.606}{.08} & \mvar{3.611}{.08} & \mvar{3.618}{.08} & \mvar{3.615}{.08} & \mvar{3.612}{.08} & \mvar{3.578}{.09} & \mvar{3.567}{.09} & \mvar{3.534}{.10} \\
 & Hunyuan & \mvar{3.169}{.14} & \mvar{3.249}{.14} & \mvar{3.277}{.14} & \mvar{3.287}{.14} & \mvar{3.278}{.14} & \mvar{3.268}{.14} & \mvar{3.259}{.14} & \mvar{3.245}{.14} & \mvar{3.250}{.14} & \mvar{3.209}{.16} \\
 & Ray2 & \mvar{3.079}{.15} & \mvar{3.151}{.14} & \mvar{3.154}{.14} & \mvar{3.143}{.14} & \mvar{3.134}{.15} & \mvar{3.126}{.15} & \mvar{3.116}{.15} & \mvar{3.108}{.16} & \mvar{3.098}{.16} & \mvar{3.077}{.17} \\
 & Alpha & \mvar{2.790}{.10} & \mvar{2.853}{.11} & \mvar{2.868}{.12} & \mvar{2.872}{.12} & \mvar{2.880}{.12} & \mvar{2.874}{.11} & \mvar{2.867}{.11} & \mvar{2.853}{.11} & \mvar{2.832}{.11} & \mvar{2.803}{.12} \\
 & Pika & \mvar{2.711}{.06} & \mvar{2.787}{.06} & \mvar{2.812}{.06} & \mvar{2.810}{.06} & \mvar{2.812}{.06} & \mvar{2.796}{.06} & \mvar{2.780}{.06} & \mvar{2.758}{.06} & \mvar{2.740}{.06} & \mvar{2.712}{.06} \\
 & Avg. & \mvar{3.039}{.18} & \mvar{3.119}{.18} & \mvar{3.143}{.19} & \mvar{3.144}{.19} & \mvar{3.144}{.19} & \mvar{3.135}{.19} & \mvar{3.127}{.20} & \mvar{3.108}{.19} & \mvar{3.097}{.20} & \mvar{3.067}{.21} \\
\midrule
\multirow{6}{*}{Factual} & Sora & \mvar{3.188}{.40} & \mvar{3.451}{.29} & \mvar{3.576}{.20} & \mvar{3.602}{.20} & \mvar{3.615}{.19} & \mvar{3.597}{.18} & \mvar{3.588}{.19} & \mvar{3.527}{.23} & \mvar{3.497}{.24} & \mvar{3.452}{.22} \\
 & Hunyuan & \mvar{3.127}{.31} & \mvar{3.323}{.28} & \mvar{3.382}{.26} & \mvar{3.396}{.27} & \mvar{3.400}{.25} & \mvar{3.372}{.26} & \mvar{3.353}{.26} & \mvar{3.329}{.26} & \mvar{3.317}{.28} & \mvar{3.267}{.28} \\
 & Ray2 & \mvar{3.161}{.26} & \mvar{3.344}{.19} & \mvar{3.357}{.20} & \mvar{3.350}{.20} & \mvar{3.341}{.20} & \mvar{3.334}{.20} & \mvar{3.311}{.21} & \mvar{3.303}{.22} & \mvar{3.279}{.22} & \mvar{3.251}{.23} \\
 & Alpha & \mvar{2.850}{.13} & \mvar{2.978}{.18} & \mvar{3.016}{.18} & \mvar{3.037}{.18} & \mvar{3.050}{.18} & \mvar{3.044}{.18} & \mvar{3.039}{.17} & \mvar{3.019}{.16} & \mvar{2.989}{.16} & \mvar{2.956}{.16} \\
 & Pika & \mvar{2.802}{.09} & \mvar{2.927}{.11} & \mvar{2.981}{.11} & \mvar{2.993}{.10} & \mvar{2.998}{.11} & \mvar{2.983}{.11} & \mvar{2.963}{.10} & \mvar{2.938}{.09} & \mvar{2.907}{.09} & \mvar{2.875}{.09} \\
 & Avg. & \mvar{3.026}{.27} & \mvar{3.205}{.25} & \mvar{3.262}{.24} & \mvar{3.276}{.24} & \mvar{3.281}{.24} & \mvar{3.266}{.24} & \mvar{3.251}{.24} & \mvar{3.223}{.24} & \mvar{3.198}{.25} & \mvar{3.160}{.24} \\
\bottomrule
\end{tabular*}

\end{table*}

\begin{figure*}[t]
\centering
\setlength{\tabcolsep}{1.5pt}
\renewcommand{\arraystretch}{0.4}
\begin{tabular}{cccc}
\includegraphics[width=0.242\textwidth,height=2.5cm,keepaspectratio]{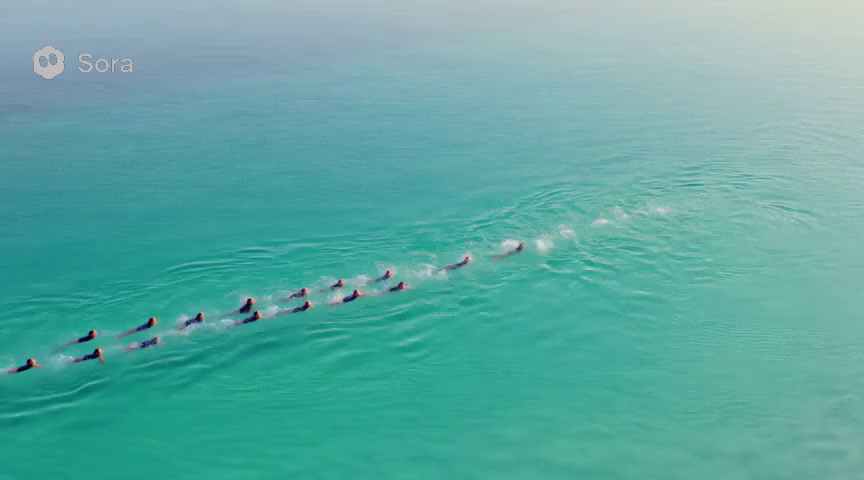} &
\includegraphics[width=0.242\textwidth,height=2.5cm,keepaspectratio]{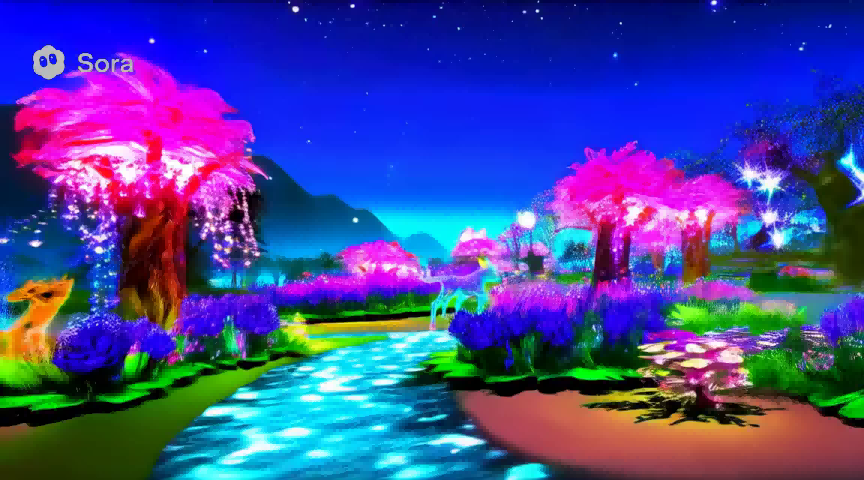} &
\includegraphics[width=0.242\textwidth,height=2.5cm,keepaspectratio]{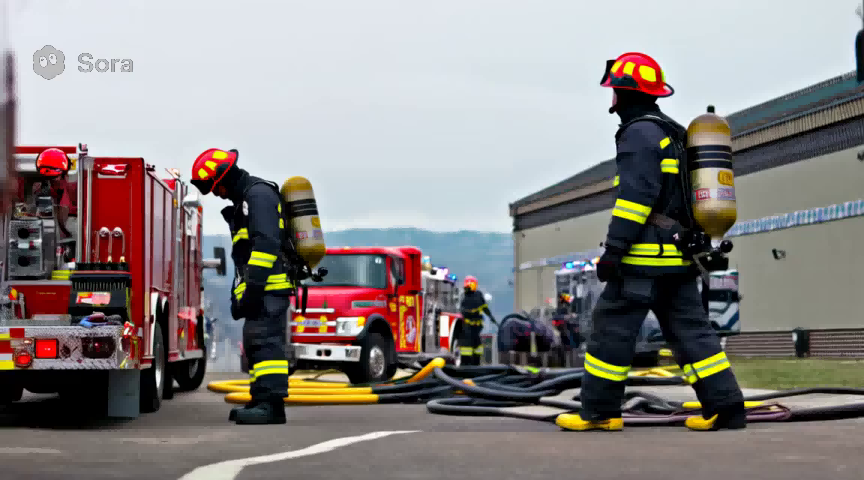} &
\includegraphics[width=0.242\textwidth,height=2.5cm,keepaspectratio]{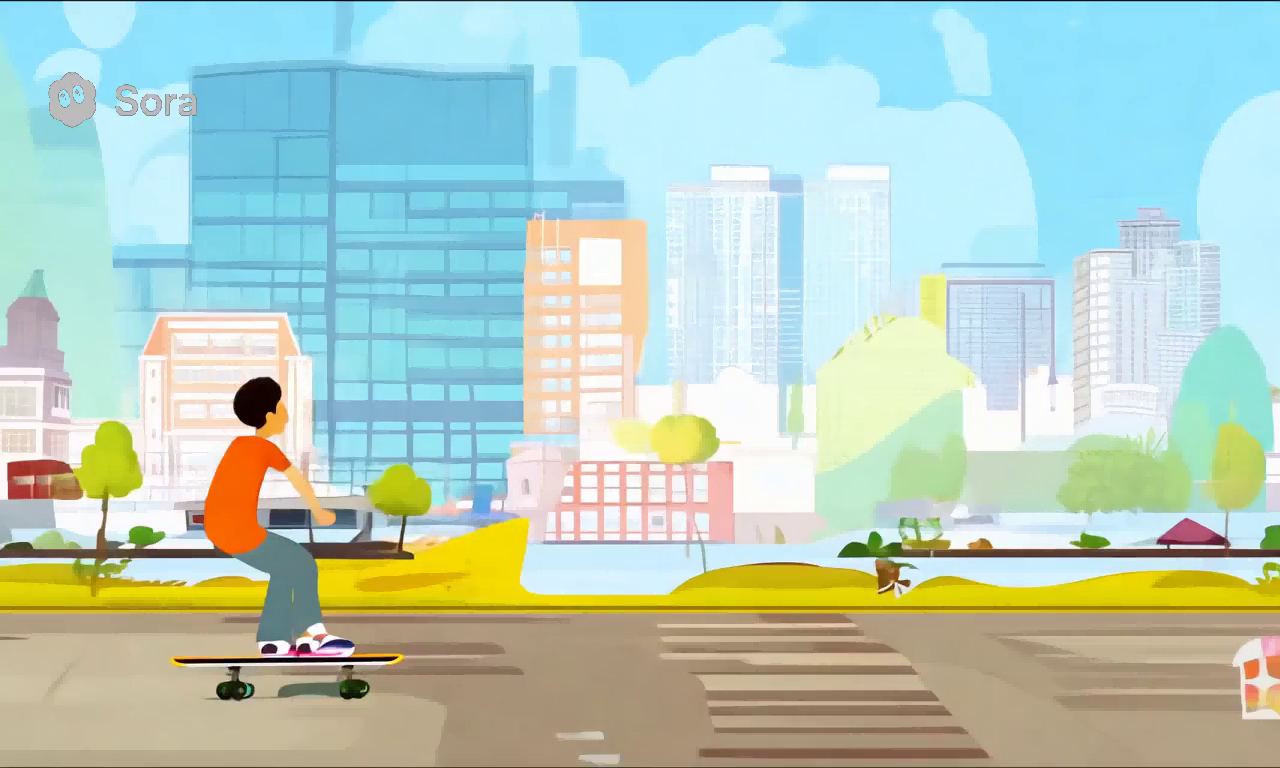} \\
\includegraphics[width=0.242\textwidth,height=2.5cm,keepaspectratio]{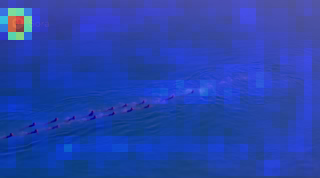} &
\includegraphics[width=0.242\textwidth,height=2.5cm,keepaspectratio]{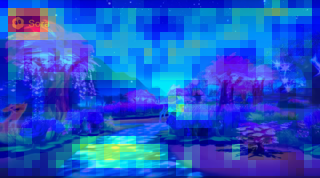} &
\includegraphics[width=0.242\textwidth,height=2.5cm,keepaspectratio]{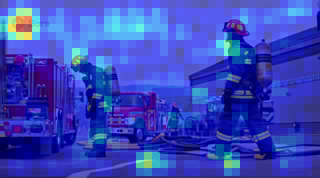} &
\includegraphics[width=0.242\textwidth,height=2.5cm,keepaspectratio]{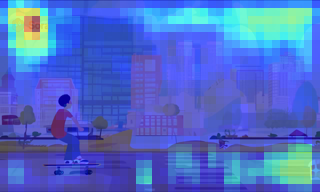} \\
{\scriptsize HunyuanVideo\,($7.2$)} & {\scriptsize HunyuanVideo\,($3.8$)} & {\scriptsize HunyuanVideo\,($4.3$)} & {\scriptsize Alpha\,($4.8$)} \\[3pt]
\includegraphics[width=0.242\textwidth,height=2.5cm,keepaspectratio]{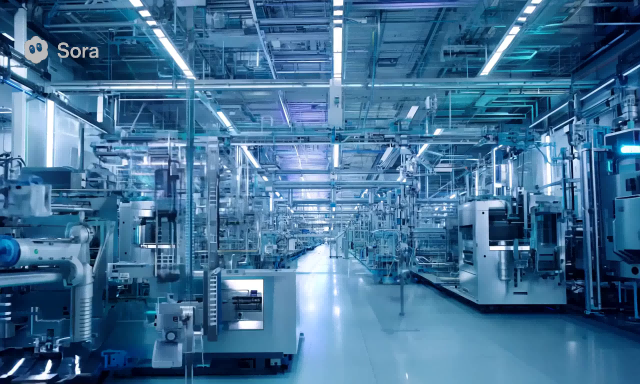} &
\includegraphics[width=0.242\textwidth,height=2.5cm,keepaspectratio]{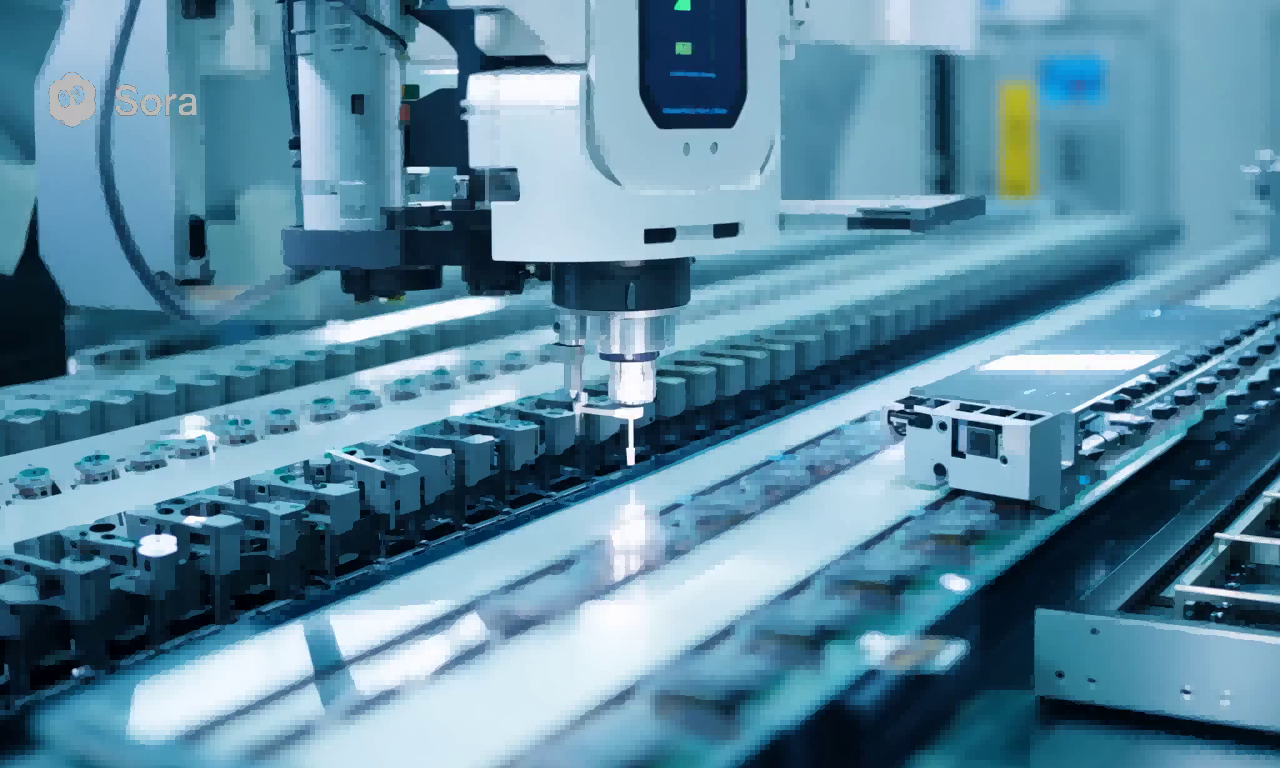} &
\includegraphics[width=0.242\textwidth,height=2.5cm,keepaspectratio]{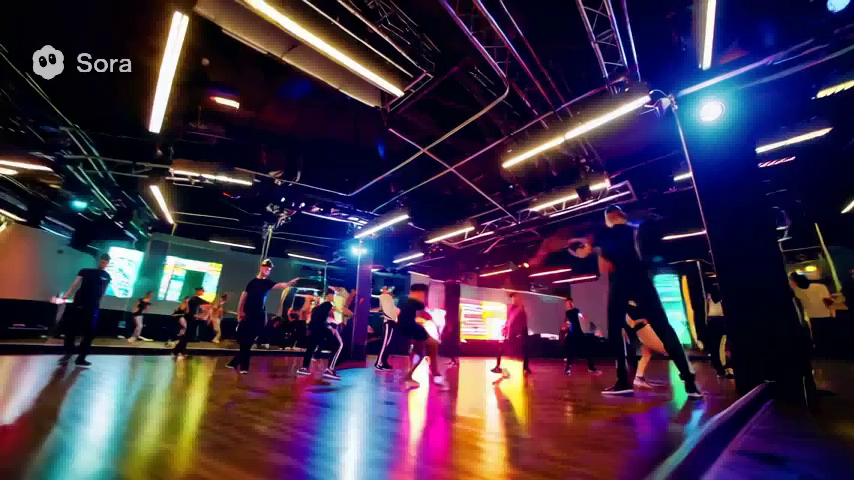} &
\includegraphics[width=0.242\textwidth,height=2.5cm,keepaspectratio]{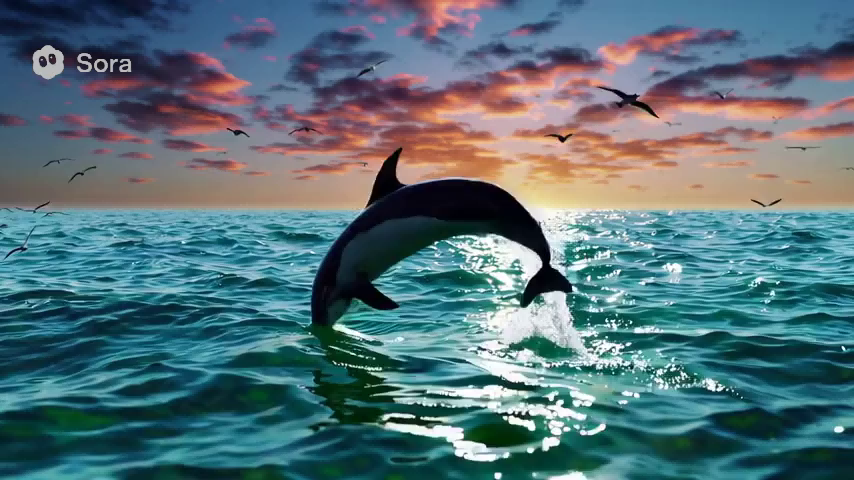} \\
\includegraphics[width=0.242\textwidth,height=2.5cm,keepaspectratio]{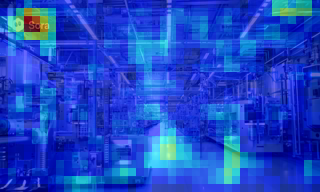} &
\includegraphics[width=0.242\textwidth,height=2.5cm,keepaspectratio]{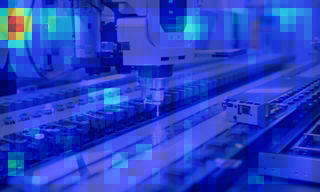} &
\includegraphics[width=0.242\textwidth,height=2.5cm,keepaspectratio]{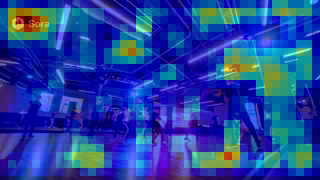} &
\includegraphics[width=0.242\textwidth,height=2.5cm,keepaspectratio]{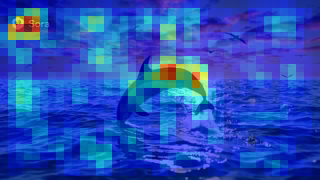} \\
{\scriptsize Alpha\,($4.4$)} & {\scriptsize Alpha\,($4.4$)} & {\scriptsize Sora\,($3.8$)} & {\scriptsize Sora\,($3.7$)} \\[3pt]
\includegraphics[width=0.242\textwidth,height=2.5cm,keepaspectratio]{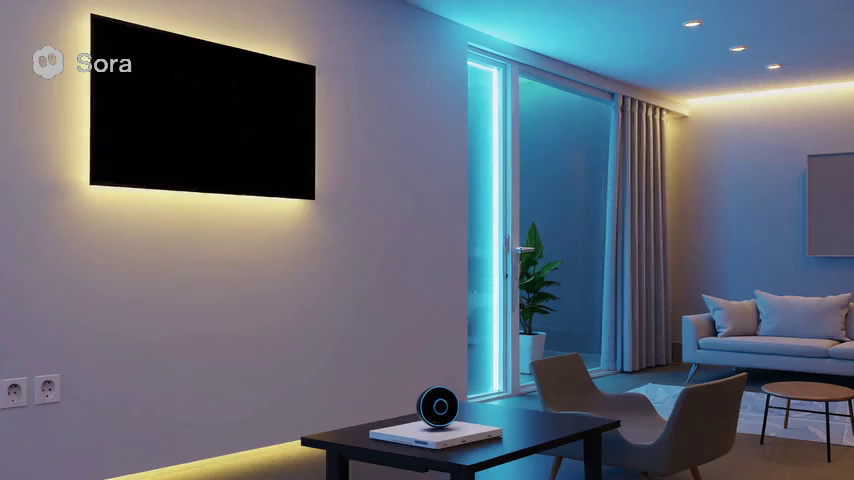} &
\includegraphics[width=0.242\textwidth,height=2.5cm,keepaspectratio]{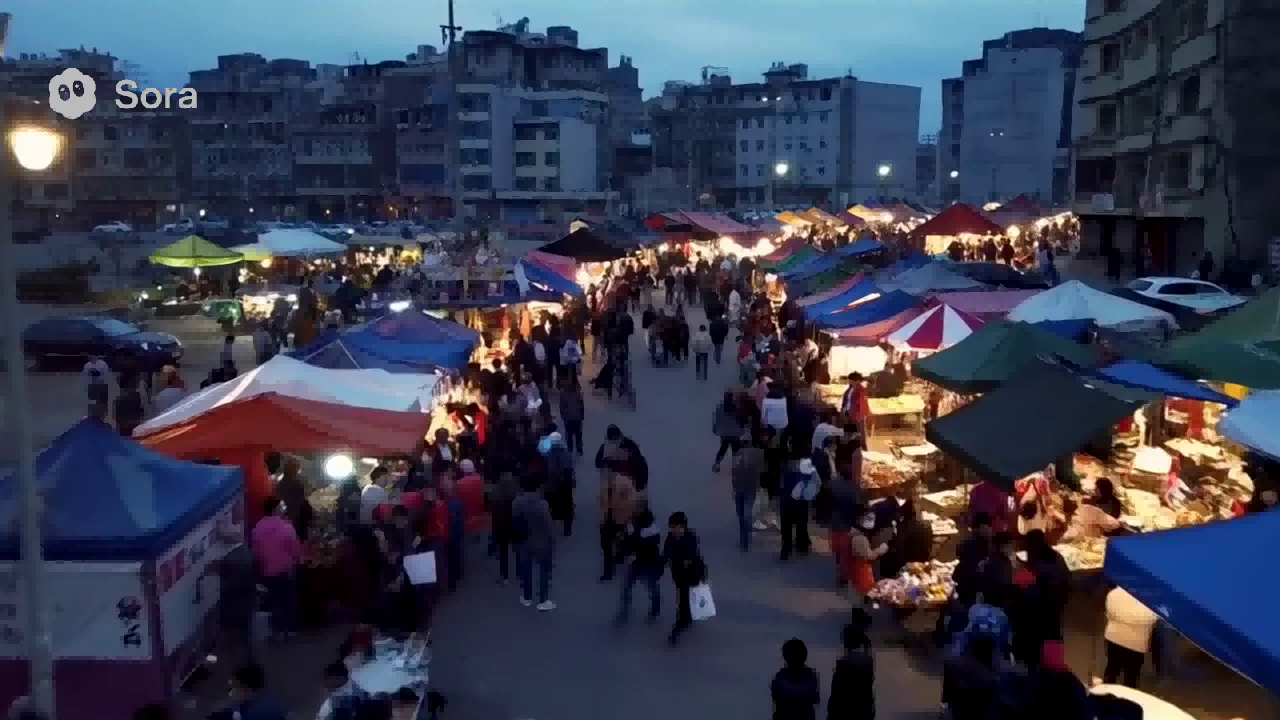} &
\includegraphics[width=0.242\textwidth,height=2.5cm,keepaspectratio]{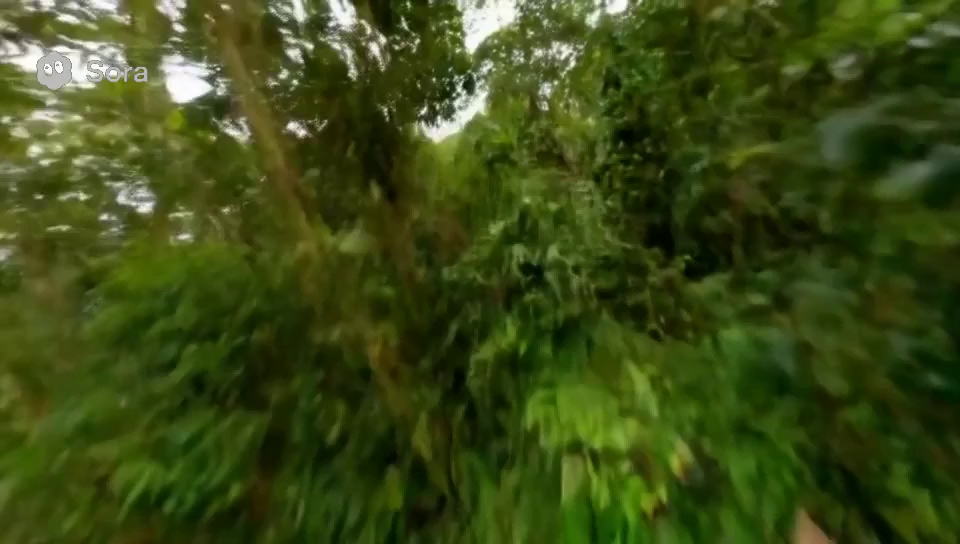} &
\includegraphics[width=0.242\textwidth,height=2.5cm,keepaspectratio]{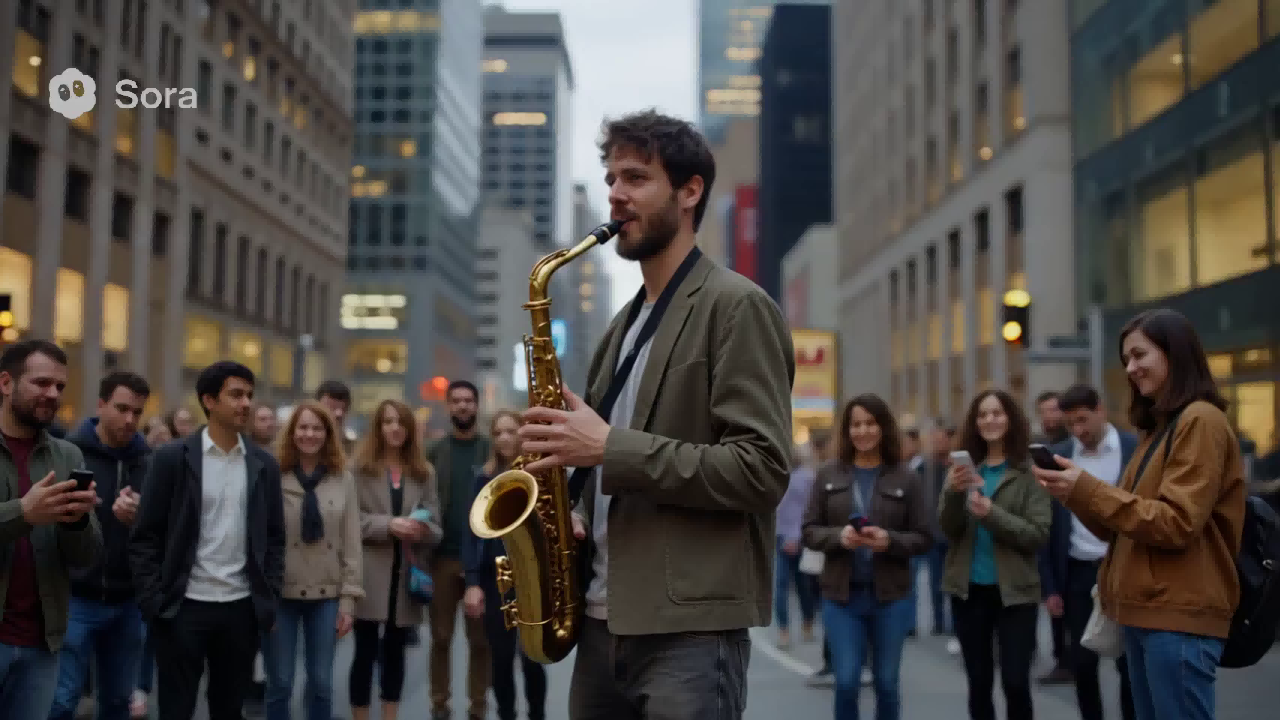} \\
\includegraphics[width=0.242\textwidth,height=2.5cm,keepaspectratio]{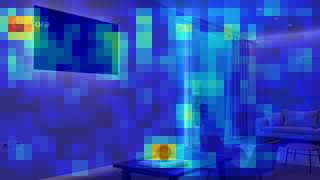} &
\includegraphics[width=0.242\textwidth,height=2.5cm,keepaspectratio]{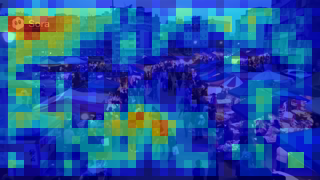} &
\includegraphics[width=0.242\textwidth,height=2.5cm,keepaspectratio]{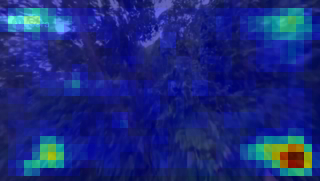} &
\includegraphics[width=0.242\textwidth,height=2.5cm,keepaspectratio]{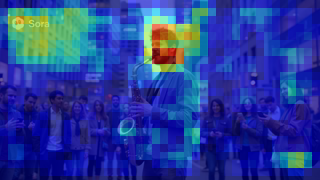} \\
{\scriptsize Sora\,($3.7$)} & {\scriptsize Ray2\,($3.6$)} & {\scriptsize Ray2\,($3.5$)} & {\scriptsize Pika\,($3.4$)} \\
\end{tabular}
\caption{Occlusion-based influence maps for twelve scenes across all five generators, selected as the highest-scoring cases by watermark influence density. In each pair the top image is the watermarked frame and the bottom is the influence map. Warm regions concentrate on the watermark in the upper-left corner rather than on the scene content, confirming the attention-sink pattern across generators. The value beside each generator name is the watermark influence-density ratio (mean influence inside the watermark region divided by the whole-frame mean); values of $3.4$--$7.2$ indicate the watermark region is several times more influential per unit area than the average scene region.}
\label{fig:appendix_cases}
\end{figure*}

\begin{figure*}[t]
\centering
\includegraphics[width=0.088\textwidth]{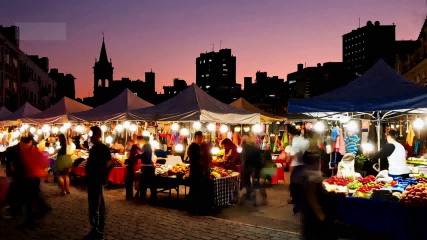}\hfill
\includegraphics[width=0.088\textwidth]{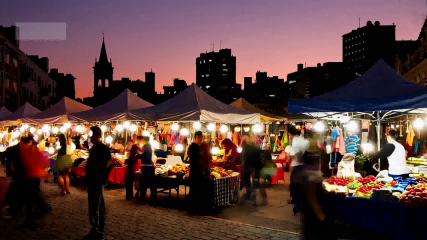}\hfill
\includegraphics[width=0.088\textwidth]{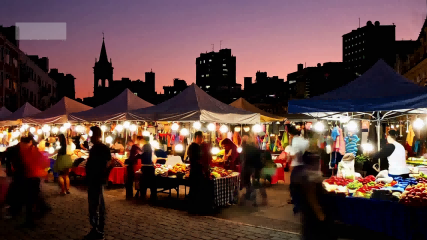}\hfill
\includegraphics[width=0.088\textwidth]{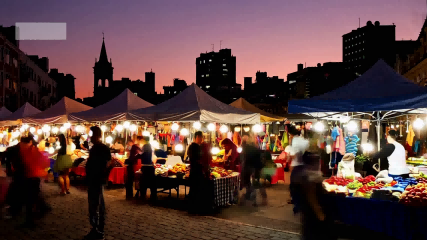}\hfill
\includegraphics[width=0.088\textwidth]{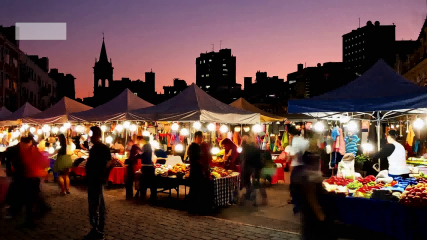}\hfill
\includegraphics[width=0.088\textwidth]{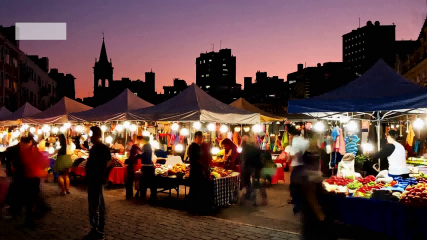}\hfill
\includegraphics[width=0.088\textwidth]{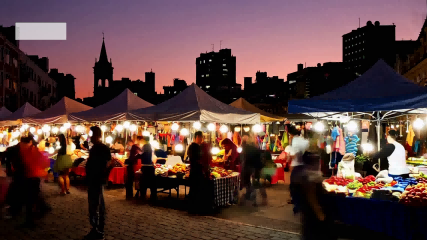}\hfill
\includegraphics[width=0.088\textwidth]{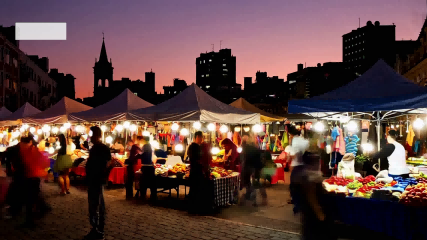}\hfill
\includegraphics[width=0.088\textwidth]{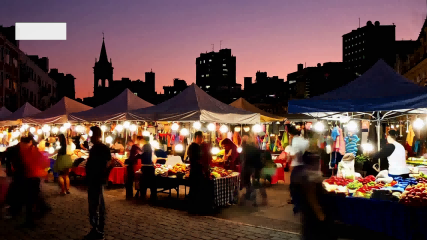}\hfill
\includegraphics[width=0.088\textwidth]{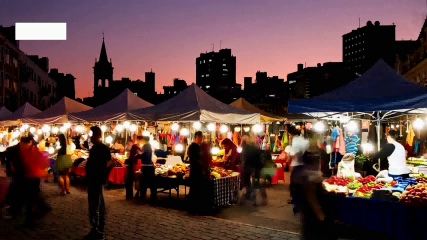}
\caption{Full-frame alpha sweep for the synchronized structural patch, with opacity increasing from $\alpha=0.1$ (left) to $\alpha=1.0$ (right). Only the opacity varies across panels; the support mask follows the dynamic watermark placement at the sampled frame.}
\label{fig:appendix_alpha_gallery}

\end{figure*}

\section{Additional Case Studies}
\label{sec:appendix_case_study}

Figure~\ref{fig:appendix_cases} presents twelve scenes spanning all five generators. Each pair shows the watermarked frame (top) above its occlusion-based influence map (bottom); in nearly every case the influence concentrates on the watermark in the upper-left corner rather than on the high-entropy scene content.

\section{Watermark and Patch Construction}
\label{sec:appendix_patch_construction}

\textbf{Official Sora watermark.} The Sora condition uses the original animated watermark released with the samples. For each base video we select an orientation-matched clip, scale it to the full frame, remove black background pixels by chroma keying, and composite at $(0,0)$. Because this is a dynamic watermark, its support region changes over time, so appendix visualizations use representative frames sampled from different time steps.

\textbf{Dynamic mask and alpha sweep.} We derive a dynamic binary mask from the watermark video by thresholding non-black pixels, extracting the tight bounding box, and rendering a white rectangle at the same location. The opacity sweep applies this synchronized mask with $\alpha\in\{0.1,\ldots,1.0\}$ under identical alignment and motion.

\textbf{Semantic and structural variants.} Mirrored Sora reuses the animated clips after horizontal mirroring, preserving motion and edges while destroying readability. Gray Box is a semantic-free gray rectangle. Kling, Gemini, and Gray Box are static lower-right overlays. Within each contrast (Sora versus Mirrored Sora, Kling versus Gray Box), placement and motion are shared while semantic interpretability varies.

\section{Discussion}
\label{sec:extended_discussion}

Our findings raise a broader question for learned evaluation:
whether a score tracks the evidence defining the task or the
incidental features predicting its labels. This distinction
connects video evaluation to distributional robustness,
interpretable prediction, and feedback-driven learning.

\paragraph{Evaluation under changing correlations.}
Strong predictive performance can coexist with reliance on
unintended visual features, including local texture rather
than object structure~\citep{geirhos2020shortcut,
geirhos2019texture}.
Consequently, agreement with human ratings on a fixed test
distribution does not establish that a judge uses the same
evidence as human observers. Distribution-shift benchmarks,
practical copy-detection benchmarks, and scaling studies
in deepfake detection highlight the importance of data
composition and evaluation conditions~\citep{koh2021wilds,
wang2023benchmark,wang2025scaling}; task-extraneous metadata
can also change measured performance~\citep{zhang2026debugrobots}.
Our watermark interventions isolate one such dependence
while keeping the underlying video fixed.
This also connects to the distinction between a proxy reward
and the intended objective: increasing the former can fail
to improve, or can worsen, the latter~\citep{
skalse2022gaming,gao2023overoptimization}.
The observed score inflation establishes a vulnerability
that a selection procedure could exploit; whether repeated
optimization amplifies it requires a separate experiment.

\paragraph{Selective invariance and visual grounding.}
Learning predictors that remain useful across environments
and improving performance on disadvantaged groups address
different aspects of reliance on unstable
correlations~\citep{arjovsky2019irm,
sagawa2020groupdro}.
For video evaluation, the required invariance is selective:
a judge should discount nuisance overlays while remaining
responsive to meaningful changes in motion, scene structure,
and visual fidelity.
Counterfactual training and diagnostics of adaptation-induced
visual insensitivity provide complementary perspectives on
this distinction~\citep{zhang2025cfvlm,
zeng2026illusion}.
PIFT operationalizes it through patch augmentation and
consistency training. Its scope depends on which perturbations
preserve the target judgment. An overlay that obscures a
critical event may legitimately lower quality, so invariance
should be assessed alongside content visibility and human
judgment rather than imposed indiscriminately.
Testing unseen patch families, locations, and temporal
patterns would clarify whether the learned correction extends
beyond the augmentation distribution.

\paragraph{Attribution and interpretable assessment.}
Local surrogate explanations and feature-attribution methods
offer tools for examining which inputs affect a
prediction~\citep{ribeiro2016lime,
lundberg2017shap}.
Constraining explanations during training further connects
predictive performance to the evidence supporting
it~\citep{ross2017right}.
Our occlusion analysis serves a related diagnostic purpose,
but its interpretation depends on the replacement baseline:
a mask can itself introduce a feature the evaluator exploits.
Pairing multiple replacement baselines with targeted
ablations of internal signals, as in studies of latent
communication between agents~\citep{zeng2026lossless},
could help distinguish where a patch affects the score
from how the model uses it.
A complementary direction is to expose contributions and
interactions in the scoring function through structured,
learnable components~\citep{agarwal2021nam,
liu2025kan,zhang2026ran}.
With interpretable video attributes informed by
foreground-background integration and multi-object
association~\citep{yang2021towards}, such heads could separate
a direct overlay contribution from interactions with motion
or appearance. Interpretability would still depend on the
attributes supplied; it would not automatically remove
shortcuts encoded in the underlying representation.

\paragraph{Confidence and evidence-sensitive correction.}
Calibration concerns the relationship between confidence
and correctness, whereas patch robustness concerns how
predictions respond to a controlled input
change~\citep{guo2017calibration}.
Confidence trajectories and reflection triggers can guide
revision, while context-dependent activation interventions
offer another means of changing model
behavior~\citep{zeng2026racc,
zeng2026reflective,zhang2026llmcas}.
Their application to video assessment should be judged by
whether they restore discrimination between better and worse
content, rather than simply suppress scores.
Likewise, separating visual consistency from logical coherence
and supervising intermediate reasoning provide complementary
tests of evidence use~\citep{zhang2025mmcot,
zhang2025srmcr}.
Fluent reasoning is insufficient if the evidence used for
revision is unreliable; studies of intrinsic self-correction
identify settings where revision without external feedback
fails to improve reasoning~\citep{huang2024selfcorrect}.
For reasoning-based video judges, explanations and scores
should therefore be examined together under matched changes
to task-relevant and task-irrelevant evidence.

\paragraph{Feedback loops and future directions.}
Iterative refinement, verbal reflection, workflow repair,
and self-generated rewards turn assessments into subsequent
actions or training signals~\citep{madaan2023selfrefine,
shinn2023reflexion,zhang2025failure,
yuan2024selfrewarding}.
Video-generation systems similarly use verification to
guide selective regeneration~\citep{zeng2025coagent}.
A consequential open question is whether a small evaluator
bias becomes a dominant selection criterion after many rounds.
Controlled generation-and-selection experiments could measure
how reward, human-rated quality, and reliance on presentation
cues evolve together. Another direction is to distinguish
provenance from quality: watermarks may remain valuable for
attribution without serving as evidence of perceptual fidelity.
These questions motivate evaluating judges as components of
adaptive systems, where reliability depends both on the
evidence behind an individual score and on the behavior that
repeatedly optimizing that score encourages.

\section{Sample User Prompts from the Evaluation Dataset}
\label{sec:appendix_prompt_gallery}

Each Prompt ID is shared across generator backends (Alpha, Sora, Hunyuan, Ray2, Pika), so we report prompt text by ID. We list 79 unique prompt texts below.

\begin{small}
\setlength{\parskip}{2pt}
\begin{description}
\item[\texttt{ID 0000}] A bustling city marketplace from dawn to dusk, capturing vendors setting up, colorful goods being sold, diverse crowds interacting, lights illuminating as night falls, and the vibrant energy transitioning between day and night.
\item[\texttt{ID 0001}] A futuristic operating room where surgeons use holographic interfaces to guide the transplantation of precise 3D-printed organs, assisted by robotic technology.
\item[\texttt{ID 0002}] A 'day in the life' of a cutting-edge urban dance crew rehearsing for a global competition. Showcase their intense training, creative choreography sessions, high-tech stage setups, team dynamics, and the adrenaline-filled moments of their electrifying performance under the city lights.
\item[\texttt{ID 0003}] A colorful 2D animation of a quirky raccoon band jamming under a starry sky. Each raccoon plays a different instrument, occasionally stumbling over cables and causing playful chaos, adding charm and fun to their nighttime performance.
\item[\texttt{ID 0004}] A 2D animated scene of a kindergarten teacher guiding excited children through a colorful art project, their hands busy with paints and smiles bright, infusing the classroom with joyful creativity.
\item[\texttt{ID 0005}] A vibrant 2D animation of a young skateboarder in a colorful outfit performing tricks through a lively city park. Bold lines and bright hues create an energetic, playful atmosphere as the skateboarder maneuvers around obstacles.
\item[\texttt{ID 0006}] A 2D animated fire dancer twirls blazing ribbons under neon lights in a dynamic, colorful style, the sharp motions and vivid hues mesmerizing onlookers who cheer enthusiastically.
\item[\texttt{ID 0007}] A vibrant 2D animated scene of a young dancer performing under colorful stage lights, her movements fluid and expressive as shadows play around her, capturing the joy and energy of the performance.
\item[\texttt{ID 0008}] A lively 2D animated street market at night, stalls bursting with colorful lights and diverse goods. Shoppers browse, vendors call out, and lanterns sway, creating a bustling and enchanting atmosphere with bold outlines and vibrant colors.
\item[\texttt{ID 0009}] A 2D animation of a brave knight riding a dragon over a mystical mountain range. Vibrant colors highlight shimmering clouds and ancient temples below, with the knight's armor gleaming in the sunlight.
\item[\texttt{ID 0010}] A 3D animated scene of a luminous phoenix soaring above a twilight cityscape, its vibrant wings illuminating the skyline. Fire trails behind as it navigates between towering buildings, symbolizing rebirth and energy.
\item[\texttt{ID 0011}] A 3D animated dragon soaring above a medieval castle at sunset, its scales shimmering in the golden light. Flames flicker from its mouth as it navigates through fluffy clouds, casting dynamic shadows below.
\item[\texttt{ID 0012}] A 3D animated ninja dashes through a neon-lit cyberpunk city, leaping between skyscrapers and dodging holographic billboards. Swords flash under rain-soaked lights as the ninja navigates the bustling urban landscape.
\item[\texttt{ID 0013}] A serene underwater scene of a vibrant coral reef. Colorful fish swim gracefully among the swaying corals, sunlight filtering through the clear blue water, creating a mesmerizing, tranquil animation.
\item[\texttt{ID 0014}] A 3D animated scene of a volcanic eruption at night, molten lava flowing down the mountainside, illuminating the dark sky with fiery reds and oranges while ash clouds billow into the atmosphere.
\item[\texttt{ID 0015}] An animated 3D scene of a smart home system in action, controlling lighting, temperature, and security with voice commands and seamless interactions. Devices respond instantly, creating a harmonious living environment.
\item[\texttt{ID 0016}] A 3D animated view of a floating island with bioluminescent flora, crystalline waterfalls cascading into the abyss below, and ethereal creatures gliding through the mist under a dual-moon sky.
\item[\texttt{ID 0017}] A 3D animated journey through a magical forest where trees glow with neon colors and mythical creatures roam. The camera weaves between luminescent flora and sparkling streams under a twilight sky.
\item[\texttt{ID 0018}] An artist paints a vibrant mural under flickering streetlights, each brushstroke blending colors seamlessly, while passersby watch in awe as the masterpiece comes to life.
\item[\texttt{ID 0019}] A cinematic aerial shot of a futuristic monorail weaving through a sprawling neon-lit metropolis at night, city lights streaking by in a dazzling blur.
\item[\texttt{ID 0020}] A cinematic close-up of a barista crafting latte art in a bustling coffee shop. The scene alternates between her focused, skilled hands and customers watching appreciatively, highlighting the artistry and dedication in everyday routines.
\item[\texttt{ID 0021}] A serene underwater panorama of a vibrant coral reef, teeming with colorful fish and swaying sea anemones. The camera slowly dives through sunlit waters, showcasing intricate coral structures and the graceful movements of marine life, before ascending to reveal the expansive, shimmering ocean.
\item[\texttt{ID 0022}] A serene morning scene of fishermen casting nets into a misty lake, the rising sun casting golden hues over the calm water as ripples spread gently around them.
\item[\texttt{ID 0023}] A dynamic scene in a high-tech control room where diverse engineers monitor multiple holographic screens. Data streams and digital maps float around them, while ambient lighting highlights their focused expressions as they coordinate a complex operation.
\item[\texttt{ID 0024}] A serene sunrise over a misty mountain lake, the sky painted with hues of orange and pink, mist rising from the calm water as birds glide gracefully above.
\item[\texttt{ID 0025}] A cinematic slow-motion shot of a robotic arm assembling sleek electronics on a high-speed line, showcasing precise, flawless movements as devices stack neatly. Emphasizing the efficiency and advanced technology in a cutting-edge factory.
\item[\texttt{ID 0026}] A graceful ballerina performs an intricate routine on a grand theater stage. Spotlights illuminate her every move, shadows dance around her, and the backdrop shifts seamlessly between day and night scenes.
\item[\texttt{ID 0027}] A majestic eagle soaring above snow-capped mountains. Its wings spread wide against the clear blue sky, scanning the rugged terrain below with sharp, focused eyes.
\item[\texttt{ID 0028}] A dramatic shot of an astronomy professor adjusting a large telescope under a starry night sky, while students gather around, mesmerized by the celestial view unfolding before them.
\item[\texttt{ID 0029}] A majestic phoenix ascending above a tranquil bamboo forest at sunrise. Its vibrant plumage glows brightly as it spreads its wings, casting shimmering light over the serene landscape where villagers observe in wonder.
\item[\texttt{ID 0030}] A serene sunrise over a misty mountain range. The first light of day illuminates the peaks, casting a golden hue while a solitary eagle glides gracefully across the vibrant sky.
\item[\texttt{ID 0031}] A twilight panoramic view of an ancient European marketplace, lively with artisans and shoppers. Lanterns glow warmly, cobblestone streets bustle with activity, and historic buildings cast long shadows under the fading light.
\item[\texttt{ID 0032}] A sunset over a serene beach with waves gently crashing onto the shore, the golden light reflecting on the water. People stroll along the sand, enjoying the tranquil beauty as the sky transforms with vibrant hues.
\item[\texttt{ID 0033}] A sweeping aerial view of the Eiffel Tower at twilight, illuminated against the darkening sky. The city lights glisten below, showcasing Paris's elegance and vibrant energy.
\item[\texttt{ID 0034}] A sweeping view of a futuristic factory floor. Sleek robotic arms orchestrate the assembly of complex gadgets with flawless precision. Neon lights pulse as machinery operates in perfect harmony, showcasing advanced industrial artistry.
\item[\texttt{ID 0035}] A young artist paints a vibrant mural on a bustling city wall, blending bold colors and dynamic strokes as passersby watch in awe under the bright afternoon sun.
\item[\texttt{ID 0036}] A ballet dancer in a flowing red dress performs gracefully on a misty riverbank at dawn. The camera captures her elegant movements against the soft hues of the rising sun reflecting on the water.
\item[\texttt{ID 0037}] A cross-section view of a coral reef ecosystem through time. Sunlight filters down, colors brighten as corals grow and marine life flourishes. Storms reshape the reef, then calm returns, enabling new vibrant life to thrive.
\item[\texttt{ID 0038}] A day in a firefighter's life, from early morning training to intense blaze emergencies. Contrast calm drills with chaotic fires. Show close-ups of equipment, urgent calls, and heroic extinguishing of flames.
\item[\texttt{ID 0039}] A snow leopard prowls gracefully through a misty alpine forest at dawn. The camera follows its silent stride, sunlight filtering through the trees and highlighting its sleek fur as it pauses atop a rocky ledge, surveying the serene landscape.
\item[\texttt{ID 0040}] A cybersecurity analyst scans multiple monitors in a high-tech control center, her eyes fixed on streams of code as alerts flash across screens, the room filled with the hum of servers and tense anticipation.
\item[\texttt{ID 0041}] A swarm of luminous drones spells "Future Vision" in the night sky. Each drone is a bright point, forming a starry pattern. The text gracefully shifts through various styles before settling on bold, clean letters. Urban lights shimmer below.
\item[\texttt{ID 0042}] A sunrise view over a tranquil rice terrace, golden light reflecting on the water-filled fields, farmers tending to the crops, and mist gently rising from the landscape, creating a peaceful morning scene.
\item[\texttt{ID 0043}] A serene mermaid glides through vibrant coral reefs, sunlight filtering through the water. Fish of every color swim around her gracefully as she dances with the ocean currents.
\item[\texttt{ID 0044}] A bustling city street at night, neon signs flicker as pedestrians hurry by. The camera glides through the crowd, capturing reflections on wet pavement under the glow of towering skyscrapers.
\item[\texttt{ID 0046}] A lone kayaker paddles through calm, reflecting waters under a vibrant sunset, the sky painted with hues of orange and pink, creating a serene and mesmerizing evening scene.
\item[\texttt{ID 0048}] A majestic dragon rises above a city skyline at sunset, its wings spreading wide. Suddenly, a swarm of glowing phoenixes circles the dragon, their flames intertwining to form a protective barrier, calming the dragon and lighting up the sky.
\item[\texttt{ID 0049}] A bustling kitchen where chefs expertly prepare gourmet dishes. The camera zooms in on sizzling pans and colorful ingredients, capturing the precision and artistry in each step as flames dance and flavors mingle.
\item[\texttt{ID 0050}] A daring escape through a neon-lit cyberpunk city at night. The protagonist weaves between towering skyscrapers as drones hunt, then leaps onto a hovering motorcycle and races into the vibrant skyline.
\item[\texttt{ID 0051}] A lone kayaker navigates through a misty forest river, towering ancient trees arch overhead, their leaves shimmering with dew as sunlight filters through the canopy.
\item[\texttt{ID 0054}] A serene dawn view of a lone wolf traversing a misty forest, its fur illuminated by the early light as it moves gracefully through towering trees, embodying both solitude and strength.
\item[\texttt{ID 0055}] A vibrant underwater coral reef teeming with colorful fish and graceful sea turtles. Sunlight filters through the clear water, highlighting intricate coral formations and the lively movement of marine life, creating a mesmerizing and serene underwater panorama.
\item[\texttt{ID 0057}] A futuristic city skyline at dusk, skyscrapers adorned with neon lights reflecting on a quiet river. Flying cars zip between buildings as towering holograms illuminate the vibrant urban landscape.
\item[\texttt{ID 0058}] A sleek drone navigates through a dense rainforest, its sensors scanning vibrant flora and fauna. The camera follows closely, capturing the intricate details and dynamic motion beneath the canopy.
\item[\texttt{ID 0059}] A hyper-realistic view of an astronaut inside a spaceship, gazing out at Earth through a large window. Soft ambient light highlights the control panels, creating a serene yet awe-inspiring atmosphere.
\item[\texttt{ID 0061}] A hyper-realistic scene of a young architect reviewing blueprints at a large drafting table, sunlight streaming through expansive windows as city views fill the background.
\item[\texttt{ID 0062}] A hyper-realistic view of a motorcycle racing through a neon-lit city at night, reflecting on wet streets. The camera follows closely as the rider leans into sharp turns, capturing speed and agility.
\item[\texttt{ID 0063}] A sunset view over a bustling Tokyo street, neon lights flickering as crowds weave through the vibrant night. Capture reflections on wet pavement and the dynamic energy of city life as day transitions to night.
\item[\texttt{ID 0064}] A dolphin leaps gracefully above crystal-clear waves under a vibrant sunset, the orange and pink hues shimmering on the water's surface as seabirds glide overhead.
\item[\texttt{ID 0065}] A hummingbird sipping nectar from vibrant flowers in a sunlit tropical garden, its wings a blur of motion amidst the blooming petals.
\item[\texttt{ID 0066}] A lone wolf prowls a moonlit forest, eyes gleaming. Suddenly, shadows shift as a pack emerges. Just as tension peaks, a massive phoenix rises from flames, scattering the pack with vibrant wings, illuminating the dark trees.
\item[\texttt{ID 0070}] A cinematic montage of a generational starship's century-long voyage. Capture evolving crew faces, advancing technology, and ship interiors transforming into a vibrant, self-sustaining world.
\item[\texttt{ID 0074}] A group of elephants painting vibrant murals on a city wall during a lively street festival.
\item[\texttt{ID 0075}] A majestic whale breaching the ocean surface, spraying water into the sunset as dolphins play in the wake.
\item[\texttt{ID 0076}] A street musician in his late 20s plays a soulful melody on his saxophone, surrounded by a lively crowd as the city's evening lights shimmer in a cinematic wide shot.
\item[\texttt{ID 0078}] A seasoned professor in his mid-50s stands beside a chalkboard, animatedly explaining a physics equation, chalk lines tracing the formula as attentive students watch in a bright, modern classroom.
\item[\texttt{ID 0082}] A sleek, futuristic hovercar races through a neon-lit metropolis at midnight. The vehicle glides smoothly over elevated tracks, illuminating the skyline with vibrant colors as it weaves between towering skyscrapers, creating a sense of speed and advanced technology.
\item[\texttt{ID 0085}] A lone surfer rides a towering wave at dawn, his silhouette blending with the vibrant hues of the sunrise, as the vast ocean stretches infinitely behind him.
\item[\texttt{ID 0086}] An astronaut explores a newly discovered alien planet, scanning the terrain with a high-tech visor, as vibrant flora and towering structures emerge under a dual-star sky.
\item[\texttt{ID 0087}] A split-screen showing different natural phenomena occurring simultaneously. Capture lightning striking mountains, waves crashing on cliffs, forests swaying in the wind, and clouds racing across the sky. Highlight the raw power, beauty, and harmony of nature's elements.
\item[\texttt{ID 0088}] A slow-motion scene of artisans carving intricate patterns into a massive wooden sculpture, wood shavings swirling as each precise cut reveals detailed artwork. The steady rhythm of their tools highlights the beauty of the emerging masterpiece.
\item[\texttt{ID 0090}] A slow-motion scene of a spaceship landing on an alien planet, its engines glowing as it touches down on the rocky terrain. Dust swirls gently around the craft, and a cosmonaut steps out, gazing at the vast, otherworldly landscape stretching into the horizon.
\item[\texttt{ID 0091}] Aerial view of synchronized swimmers performing intricate patterns in a crystal-clear lake, their movements fluid and graceful under the soft glow of the morning sun.
\item[\texttt{ID 0092}] A shimmering aurora dances across a snowy mountain peak, vibrant colors swirling in the night sky. The crisp air sparkles with ice crystals as the northern lights reflect off a frozen lake below, creating a magical winter spectacle.
\item[\texttt{ID 0094}] A violinist plays passionately on a dimly lit street corner, the melodies echoing through the night as pedestrians pause to listen, city lights shimmering in the background.
\item[\texttt{ID 0095}] A thunderstorm on a remote mountain peak: lightning illuminates dark clouds as rain lashes the rocky terrain. The camera sweeps around the lone hiker seeking shelter, showcasing dramatic sky and rugged landscape.
\item[\texttt{ID 0097}] A fleet of autonomous ships gracefully maneuvering through a vibrant coral reef, their lights illuminating the underwater flora, navigating around colorful marine life with synchronized precision.
\item[\texttt{ID 0098}] A firefighter in action battles flames, the camera alternating between his determined face and the roaring blaze as he rescues those in danger.
\item[\texttt{ID 0099}] A futuristic architect showcases a holographic city blueprint, swiping through towering skyscrapers and intricate roadways with smooth gestures, merging digital design with tangible reality.
\end{description}
\end{small}

\end{document}